\PassOptionsToPackage{table}{xcolor}
\PassOptionsToPackage{hyphens}{url}
\documentclass[letterpaper]{article}
\let\originaladdcontentsline\addcontentsline
\newif\ifaaai
\IfFileExists{aaai2027.sty}{%
  \aaaitrue
  \usepackage{aaai2027}%
}{%
  \aaaifalse
  \usepackage[margin=0.74in,columnsep=0.22in]{geometry}%
  \usepackage{times}%
}
\usepackage[T1]{fontenc}
\usepackage[utf8]{inputenc}
\usepackage{fix-cm}
\usepackage[hyphens]{url}
\usepackage{natbib}
\usepackage[protrusion=false]{microtype}
\usepackage{xspace,pifont,textcomp}
\usepackage{amsmath,amssymb,mathtools,bm}
\usepackage[mathscr]{euscript}
\usepackage{xcolor}
\usepackage{graphicx,caption}
\usepackage{array,booktabs,longtable,makecell,multirow,ragged2e,tabularx}
\usepackage{algorithm}
\usepackage{algpseudocode}
\usepackage{listings,enumitem}
\usepackage{xparse,tikz}
\usetikzlibrary{arrows.meta,positioning,fit,calc}
\ifaaai\else
  \usepackage[pdfusetitle,hidelinks,hypertexnames=false]{hyperref}
\fi

\AtBeginDocument{\addtocontents{toc}{\protect\setcounter{tocdepth}{-1}}}
\ifaaai
  \ifdefined
  \fi
\else
\AddToHook{env/longtable/before}{\setlength{\LTright}{\fill}}
\renewcommand{\arraystretch}{1.04}
\makeatletter
\newcommand{\affiliations}[1]{\def\paperaddresses{#1}}
\renewcommand{\maketitle}{%
  \twocolumn[{%
    \centering
    {\fontsize{15.5}{18.5}\selectfont\bfseries\@title\par}
    \vspace{0.9em}
    {\large\bfseries\@author\par}
    \vspace{0.25em}
    {\normalsize\paperaddresses\par}
    \vspace{1.8em}
  }]%
}
\newenvironment{links}{\par\smallskip\begingroup\small\raggedright}%
  {\par\endgroup\smallskip}
\makeatother

\IfFileExists{aaai2027.bst}{\bibliographystyle{aaai2027}}{\bibliographystyle{plainnat}}

\fi

\newcommand{\supplementheading}{%
  \begin{center}
    {\bfseries\supplementtitle\par}
    \vspace{0.5em}
    {\supplementauthor\par}
  \end{center}%
}

\NewDocumentCommand{\numbercircle}{>{\SplitArgument{1}{,}}m}{%
  \numbercircleaux#1%
}

\NewDocumentCommand{\numbercircleaux}{mm}{%
  \begingroup
  \definecolor{circlefill}{HTML}{#2}%
  \tikz[baseline=(num.base)]{%
    \node[
      circle,
      fill=circlefill,
      draw=black,
      text=black,
      line width=0.5pt,
      minimum size=1.15em,
      inner sep=0pt,
      font=\normalsize\bfseries
    ] (num) {#1};
  }%
  \endgroup
}

\newcommand{\legendbox}[1]{%
  \begingroup
  \setlength{\fboxsep}{0pt}%
  \setlength{\fboxrule}{0.45pt}%
  \raisebox{0.18ex}{%
    \fcolorbox{black}{#1}{%
      \rule{0pt}{1.1ex}%
      \rule{2.2ex}{0pt}
    }%
  }%
  \endgroup
}

\NewDocumentCommand{\colorsquare}{m g}{%
  \begingroup
  \definecolor{squareoutline}{HTML}{#1}%
  \tikz[baseline=-0.55ex]{%
    \node[
      rectangle,
      fill=white,
      draw=squareoutline,
      text=black,
      line width=0.7pt,
      minimum width=1em,
      minimum height=1em,
      inner sep=0pt,
      font=\scriptsize\bfseries
    ] {\IfNoValueTF{#2}{}{#2}};
  }%
  \endgroup
}

\definecolor{fixedgray}{HTML}{EEEEEE}
\definecolor{realworldblue}{HTML}{DDEBF7}

\definecolor{HeaderCyan}{RGB}{62,178,196}
\definecolor{TitleBlue}{RGB}{62,178,196}

\definecolor{LightGray}{RGB}{244,247,248}
\definecolor{lightgray}{RGB}{245,245,245}
\definecolor{headerblue}{RGB}{30,60,120}
\definecolor{promptblue}{RGB}{235,245,255}

\definecolor{questionblue}{RGB}{35,92,145}
\definecolor{answerorange}{RGB}{176,92,20}
\definecolor{algorithmviolet}{RGB}{101,67,145}
\definecolor{resultgreen}{RGB}{38,120,82}

\newcolumntype{P}[1]{%
  >{\RaggedRight\arraybackslash}p{#1}%
}

\newcolumntype{C}[1]{%
  >{\Centering\arraybackslash}p{#1}%
}

\providecommand{\score}[1]{\textbf{#1}}

\lstdefinestyle{promptstyle}{
  backgroundcolor=\color{promptblue},
  basicstyle=\ttfamily\scriptsize,
  frame=single,
  rulecolor=\color{blue!25},
  breaklines=true,
  breakatwhitespace=true,
  breakindent=0pt,
  columns=fullflexible,
  keepspaces=false,
  showstringspaces=false,
  linewidth=\columnwidth,
  xleftmargin=0pt,
  xrightmargin=0pt,
  framexleftmargin=3pt,
  framexrightmargin=3pt,
  framesep=3pt,
  aboveskip=4pt,
  belowskip=4pt
}

\newcommand{\fallbackhumanicon}{%
  \begin{tikzpicture}[
    baseline=-0.55ex,
    x=0.72ex,
    y=0.72ex
  ]
    \fill[HeaderCyan!35] (0,0) circle (1.55);

    \fill[brown!80!black]
      (-0.58,0.78)
      -- (-0.68,1.15)
      -- (-0.24,1.02)
      -- (0.10,1.22)
      -- (0.62,1.04)
      -- (0.56,0.65)
      -- cycle;

    \fill[orange!35]
      (0,0.55) circle (0.52);

    \fill[orange!35]
      (-0.18,0.18) rectangle (0.18,-0.25);

    \fill[blue!65!black,rounded corners=0.12ex]
      (-0.85,-1.28) rectangle (0.85,-0.18);
  \end{tikzpicture}%
}

\newcommand{\fallbackroboticon}{%
  \begin{tikzpicture}[
    baseline=-0.55ex,
    x=0.72ex,
    y=0.72ex
  ]
    \fill[orange!75] (0,0) circle (1.55);

    \fill[white,rounded corners=0.18ex]
      (-0.70,0.25) rectangle (0.70,1.05);

    \fill[cyan!75!blue,rounded corners=0.12ex]
      (-0.48,0.55) rectangle (0.48,0.82);

    \fill[yellow!85!orange]
      (-0.91,0.48) rectangle (-0.70,0.91);
    \fill[yellow!85!orange]
      (0.70,0.48) rectangle (0.91,0.91);

    \fill[white,rounded corners=0.18ex]
      (-0.82,-1.20) rectangle (0.82,0.08);

    \fill[cyan!55!blue]
      (-0.45,-0.82) rectangle (0.45,-0.22);

    \fill[yellow!90!orange]
      (0,-0.34)
      -- (-0.23,-0.68)
      -- (0.23,-0.68)
      -- cycle;
  \end{tikzpicture}%
}

\DeclareRobustCommand{\humanicon}{%
  \IfFileExists{human_icon.png}{%
    \raisebox{-0.22\height}{%
      \includegraphics[
        height=3.2ex,
        keepaspectratio
      ]{human_icon.png}%
    }%
  }{%
    \fallbackhumanicon
  }%
}

\DeclareRobustCommand{\roboticon}{%
  \IfFileExists{robot_icon.png}{%
    \raisebox{-0.22\height}{%
      \includegraphics[
        height=3.2ex,
        keepaspectratio
      ]{robot_icon.png}%
    }%
  }{%
    \fallbackroboticon
  }%
}

\newcommand{\qslot}[1]{%
  \textcolor{questionblue}{%
    \texttt{\{#1\}}%
  }%
}

\newcommand{\aslot}[1]{%
  \textcolor{answerorange}{%
    \texttt{\{#1\}}%
  }%
}

\newcommand{\resultvalue}[1]{%
  \textcolor{resultgreen}{%
    \textbf{#1}%
  }%
}

\newcommand{\FLaME}{FLaME\xspace}
\newcommand{\FLaMESim}{FLaME-Sim\xspace}

\newcommand{\SE}{\mathrm{SE}}
\newcommand{\IG}{\mathrm{IG}}

\newcommand{\cmark}{\ding{51}}
\newcommand{\xmark}{\ding{55}}

\providecommand{\cref}[1]{Table~\ref{#1}}

\title{FLaME: Grounding Large Language Models for Embodied Reasoning of \\ Spatial Processes}

\author{Sai Krishna Ghanta and Ramviyas Parasuraman}
\affiliations{Heterogeneous Robotics Research Lab \\
Institute for Artificial Intelligence and School of Computing, University of Georgia, Athens, GA 30602, USA\\
emails: sai.krishna@uga.edu, ramviyas@uga.edu}

\begin{document}

\maketitle

\begin{abstract}
AI foundation models have significantly improved spatial reasoning over qualitative and quantitative relationships among physical objects, but many applications in robotics and sensing require reasoning about continuous spatial processes, such as temperature, gas, and radio propagation. These processes vary across space, are only partially observed through sparse measurements, and are shaped by physical structure and objects. To address this problem, we propose FLaME, which constructs a hierarchical spatial memory by combining scene context with spatial beliefs. By coupling this memory with large language models (LLMs), FLaME guides embodied decision-making and answers queries about partially observed spatial processes. To reason beyond current observations, FLaME couples this memory with a counterfactual model that predicts how the field changes under structured interventions. We also introduce FLaME-Sim, a simulator that generates diverse scenarios with ground-truth spatial fields and environment-specific Q\&A pairs, and provides an embodied robotic interface for active sensing and perception measurements, reconstructing scene and spatial fields. We evaluate FLaME in both simulated and real-world experiments on static indoor WiFi fields across seven reasoning categories. In simulation, FLaME improves the overall reasoning score by 19.9 percentage points over the strongest baseline, demonstrating that grounding language in spatial memory enables embodied agents to sense, reason, and predict the effects of interventions on spatial processes.

\end{abstract}

\begin{links}
    \textbf{Code:} \textcolor{magenta}{\url{https://github.com/herolab-uga/FLAME}}\par
    \textbf{Project Website, Videos, and Supplementary Materials:} \textcolor{magenta}{\url{https://herolab-uga.github.io/FLAME/}}
\end{links}

\section{Introduction}

Recently, foundation models \citep{chen2024spatialvlm} have been shown to exhibit advanced spatial reasoning over qualitative and quantitative relationships among physical objects. Most prior work on embodied spatial reasoning, such as PaLM-E \citep{3618408.3618748} and SpatialRGPT \citep{cheng2024spatialrgpt}, primarily focuses on reasoning over directly observable geometric structures and semantic object labels. However, many applications in robotics and smart sensors, such as disaster response and environmental monitoring, require reasoning beyond discrete object relationships. Instead, they require reasoning about latent and continuous spatial processes (fields) that are only partially observed through sparse measurements and are shaped by the physical environment. For instance, WiFi propagation is influenced by walls and objects, especially electronic devices such as microwave ovens, which can interfere with wireless signals~\citep{nassar2011stochastic,latif2024hgp}.

\begin{figure}[t]
\centering
\includegraphics[width=\columnwidth]{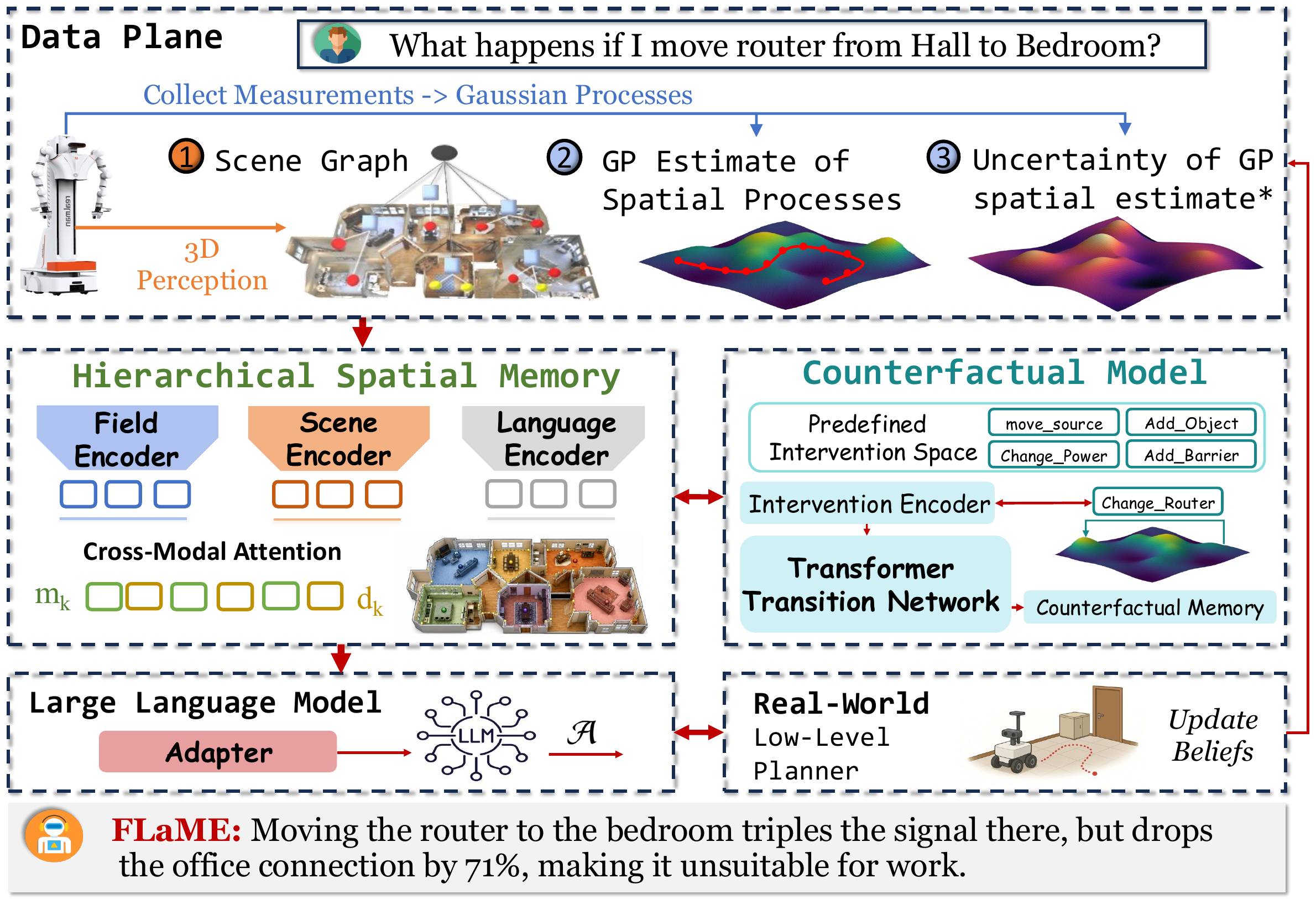}
\caption{\textbf{Overview of FLaME}: grounding LLMs in embodied reasoning through scene understanding, probabilistic field modeling, counterfactual reasoning, and active sensing. The language encoder embeds scene graph labels.}
\label{fig:methodology}
\end{figure}

Reasoning over these spatial processes introduces three core challenges. First, they are defined over a spatial manifold, requiring a unified representation of both the field and its environmental context. Second, because these fields are partially observed via sparse point measurements, deterministic maps are insufficient for capturing the inherent uncertainty. Consequently, an embodied agent must actively map the environment and reconstruct the field online using continuous spatial process models, maintaining a calibrated probabilistic belief to manage epistemic uncertainty. Third, environmental geometry dictates field dynamics, making counterfactual predictions difficult. Because passive observations only reflect the current state, purely statistical models fail when the environment changes. To predict outcomes such as relocating a source or modifying the environment, the agent must explicitly model how structured interventions alter the spatial field rather than relying solely on superficial correlations.

To resolve these core limitations, we propose a novel framework termed FLaME, which structures hierarchical spatial memory as a scene graph paired with continuous spatial field beliefs computed via Gaussian Processes and couples this memory with a counterfactual model to predict field dynamics under structural interventions, as shown in Fig. \ref{fig:methodology}. Furthermore, FLaME closes the embodied reasoning loop by enabling the LLM to select information-theoretic sensing actions that reduce uncertainty and gather the evidence needed to answer the user’s query. Because training this framework requires tightly coupling continuous latent fields with natural language, exposing a critical lack of ground-truth training data, we also developed FLaME-Sim, an embodied simulation engine that can generate WiFi signal fields in diverse indoor environments with deterministic Q\&A pairs to enable supervised learning. Furthermore, we validate FLaME through extensive simulations and real-world WiFi experiments, demonstrating significant improvements in reasoning accuracy and sensing efficiency over supervised baselines.

\section{Related Work \& Background}

\noindent\textbf{Modeling and Reasoning of Spatial Processes:} Modeling continuous processes is typically performed through spatial latent models such as Gaussian Processes (GP)~\citep{patel2022accurate,ghanta2025mgprl,gu2012spatial}. These models provide a posterior spatial estimate of the process and quantify the predictive uncertainty based on observed data and the assumed covariance structure. Most embodied frameworks sample the physical environment using information-theoretic functions. Guided by predictive uncertainty, these functions direct mobile robots to explore uncertain regions or exploit certain regions~\citep{JakkalaAOA26, munir2023exploration}.
However, these functions remain largely heuristic: they typically use predictive uncertainty as a proxy for exploration value, rather than reasoning about what the user ultimately wants to know or achieve.  Consequently, robots often deplete sensing budgets on observations irrelevant to the user's goals. Moreover, the reconstructed spatial fields are often left for manual interpretation rather than being integrated into an autonomous reasoning loop. To address these open challenges in user-aligned information gathering, this work introduces a framework that tightly couples task and question-directed sensing with embodied reasoning over spatial beliefs.

\noindent\textbf{Spatial Reasoning \& Embodied AI:}
Recent research has increasingly focused on spatial reasoning capabilities of foundation models, specifically examining their ability to comprehend qualitative and quantitative spatial relations and perform geometric reasoning in 3D environments ~\citep{ma20253dsrbench}. A critical driver of this progress is the use of domain-specific data for model alignment. However, while training foundation models on large-scale 3D spatial datasets significantly enhances their baseline understanding \citep{chen2024spatialvlm}, effective spatial reasoning ultimately requires grounding this data in structured representations \citep{cheng2024spatialrgpt}.

In parallel, embodied visual reasoning explores how agents navigate environments to answer questions grounded in physical scenes~\citep{yang20253d}. However, most of these works consider visual evidence of discrete objects, but active embodiment is a fundamental prerequisite when the target entity is a continuous spatial process. Because the agent is restricted to point measurements, it must actively deduce where to navigate to meaningfully minimize uncertainty. Fundamentally, we utilize foundation models for embodied reasoning to close the reasoning loop in information gathering systems, directly addressing user queries while tackling the core challenges of structured representation and counterfactual reasoning.

\noindent\textbf{Counterfactual Reasoning:} Answering ``what-if'' questions is essential for embodied spatial intelligence ~\citep{zhang2024if,xu2025defacto}. Recent evaluations demonstrate that state-of-the-art LLMs (e.g., DeepSeek-V3) achieve only near-random accuracy on formal counterfactual reasoning tasks \citep{chen2026counterbench}. As emphasized by \citet{pearl2009causality}, counterfactual reasoning cannot rely on text generation; it requires evaluating an alternative world explicitly grounded in an interventional premise. Existing counterfactual methods \cite{chen2023counterfactual} improve robustness by training on discrete counterfactuals, encouraging models to prioritize causally relevant cues over superficial correlations. However, these approaches are not suitable for our setting, but they provide a critical intuition for predicting counterfactual worlds under intervention for reasoning. Building on this intuition, we develop an intervention-conditioned counterfactual model that can predict how spatial processes evolve under interventions.

\section{Proposed Methodology}

We consider an embodied agent operating in an environment
$\Omega \subset \mathbb{R}^{2}$ that contains a latent scalar spatial process
represented as a continuous field $f:\Omega\rightarrow\mathbb{R}$. The user provides
either a natural language question or task $\mathcal{Q}$. The agent may start at time
$t$ with a pre-acquired data plane
$\mathcal{P}_t=(G_t,\mu_t,\sigma_t^2)$ and a minimal embodied state
$b_t=(T_t,\kappa_t)$, all expressed in a shared world coordinate frame $\mathcal{W}$, where $G_t=(V_t,E_t)$ is a scene graph \numbercircle{1, FFB27F}, $\mu_t$ is the current estimate
of the spatial field using a GP \numbercircle{2, B4CDE6}, $\sigma_t^2$ represents uncertainty over that estimate \numbercircle{3, B4CDE6},
$T_t\in SE(2)$ is the robot pose in $\Omega$, and $\kappa_t$ is the remaining
interaction step limit. The scene graph $G_t$ encodes rooms and objects as vertices $V_t$ and their topological relations as edges $E_t$, extracted from 3D observations through the existing open-vocabulary 3D graph method, ConceptGraphs~\citep{gu2024conceptgraphs}. The objective of the agent is to produce a grounded answer for a query $\mathcal{Q}$ by understanding current evidence or navigating the environment to gather more evidence through an embodied action space $\mathcal{A}=\{\mathrm{Navigate}(r),\mathrm{Answer}(\hat{a})\}$, as shown in Fig. \ref{fig:methodology}.

While the agent is navigating, it collects measurements $y_i$ of the spatial process at locations $x_i$, forming the dataset $\mathcal{D}_t=\{(x_i,y_i)\}_{i=1}^{n_t}$ for $n_t$ measurements. It then updates a Gaussian Process (GP) regressor \citep{williams2006gaussian} over the field using $\mathcal{D}_t$, yielding an updated posterior mean $\mu_t(x)$ and posterior variance $\sigma_t^2(x)$, where $\mu_t(x)$ predicts the estimated process value and $\sigma_t^2(x)$  quantifies uncertainty at location $x$. We initialize the squared exponential kernel with length scale 1\,m and signal standard deviation 10\,dB, and use an initial noise standard deviation of 2\,dB. The updated posteriors are written back into the data plane $\mathcal{P}_t=(G_t,\mu_t,\sigma_t^2)$. If new 3D observations modify the scene graph, we update its nodes and edges in $G_t$ as well.

The data plane is first encoded into a hierarchical spatial memory \colorsquare{93C572}{$M_t$}, which organizes the scene graph and spatial beliefs into hierarchical spatial tokens. Furthermore, we use an intervention encoder that can determine
whether the question requires counterfactual reasoning. For counterfactual questions, a non-null edit $\hat e$ activates the pretrained counterfactual model to construct a  counterfactual memory \colorsquare{00F0FF}{$M^{\mathrm{cf}}_t$}. The LLM is conditioned on the query, the current memory, and (when applicable) the counterfactual memory, and it selects an embodied action $a_t\in\mathcal{A}$. Inspired by \citet{gordon2018iqa} and \citet{wang2025embodied}, the role of embodiment is to update the data plane when the current memory does not contain sufficient evidence for reliable answering.  To adapt the LLM to this memory-conditioned decision interface, we perform supervised fine-tuning on ground-truth embodied Q\&A pairs and on an auxiliary sensing objective.

\subsection{Hierarchical Spatial Memory}
\label{sec:spatial-memory}

Reasoning about spatial processes is intrinsically multi-scale, challenging language models to develop better ways to link local geometry with global trends. Prior approaches \citep{10562175, 11051039} perform spatial reasoning with LLMs by flattening continuous fields into textual summaries, which discards the structural organization needed for fine-grained reasoning. FLaME introduces a hierarchical dual-encoder spatial memory that jointly represents scene and spatial beliefs across multiple spatial scales for language-based reasoning.

From the data plane $\mathcal{P}_t$, we implement the scene encoder as a graph
attention encoder over $G_t$: each node $v\in V_t$ is represented by a pretrained
text embedding of its label, its geometric support $S_v$, and its
centroid $c_v$ in $\mathcal{W}$. To capture structural relationships, each edge
$(u,v)\in E_t$ has a relation label, which conditions the message passed
between neighboring nodes, following graph attention for scene graph
reasoning~\citep{li2019relation}. Furthermore, a convolutional field encoder processes rasterized posterior belief
$[\mu_t,\log(\sigma_t^2)]$.

In parallel, FLaME builds a hierarchical memory $M_t=\{m_k\}_{k=1}^{K}$, where $k$ indexes a
spatial memory token and each token is anchored to a support region
$\Omega_k\subseteq\Omega$. These supports define six spatial token types arranged hierarchically: (1) a global token over the full map $\Omega$, (2) a room token over each room $S_r$, (3) patch tokens over local subdivisions of each room, (4) boundary tokens over narrow bands surrounding walls, (5) object tokens over object footprints, and (6) epistemic tokens over the high-uncertainty subset of a room $S_{r,l}^{\mathrm{unc}}\subseteq S_r$ whose posterior variance exceeds the chosen quantile threshold, preserving distinct uncertain regions as separate tokens\footnote{Each memory token is paired with a typed descriptor containing its token type, parent index, semantic label, centroid, spatial extent, and regional statistics of the posterior mean and variance over $\Omega_k$.}. For each support $\Omega_k$, the graph encoder produces a structural feature $h_k$ by attention pooling the encoded scene graph nodes whose spatial supports overlap $\Omega_k$. The field encoder produces raster features $\{\phi_j\}_{j=1}^J$ at cell centers $c_j \in \Omega$, which are each augmented with a positional encoding to yield $\tilde{\phi}_j = \phi_j + E_{\mathrm{pos}}(c_j)$ and grouped to define the local field set $\mathcal{F}_k = \{\tilde{\phi}_j \mid c_j \in \Omega_k\}$.

The hierarchical memory token $m_k$ is formed by cross-modal attention using $h_k$ as
the query and the local field set $\mathcal{F}_k$ as keys and values. We train the memory module with a weighted objective over the memory tokens. First, a reconstruction term requires memory $M_t$ to recover the posteriors $[\mu_t,\log(\sigma_t^2)]$ in the current data plane $\mathcal{P}_t$. Second, an alignment term encourages each
structural feature $h_k$ and its pooled local field feature
of $\mathcal{F}_k$ to describe the same support region.
Third, a hierarchy term enforces consistency between parent tokens and their child
tokens. Thus, the learning objective combines posterior reconstruction, structural-field alignment, and parent-child hierarchy consistency.

\subsection{Counterfactual Model}
\label{sec:cf_world_model}

We develop a counterfactual model that converts hypothetical language into structured interventions and predicts their effects on continuous spatial fields. This enables FLaME to answer what-if questions by explicitly constructing an alternative spatial belief before the proposed intervention is physically implemented. Given a natural-language question $\mathcal{Q}$ and the current memory $M_t$, an intervention encoder $\mathcal{E}_{\mathrm{edit}}$ extracts a
structured intervention $\hat{e}$ and a continuous intervention representation
$z_{\mathrm{cf}}$.  The intervention is represented as $\hat{e}=(\hat{u},\hat{\eta})$, where $\hat{u}$ denotes the edit type, and $\hat{\eta}$ specifies
its parameters. For
example, ``What if the router were twice as powerful?'' is represented by the
edit type \texttt{change\_power}, the referenced source, and a power multiplier
of $2$. Questions that do not require counterfactual reasoning are assigned a
null intervention, which bypasses the model. We predefine an intervention space of 20 classes covering parametric, geometric and topological changes and the null edit. In addition, the intervention encoder is
directly supervised to recover the edit type and edit
parameters, ensuring the parameters are explicitly preserved.

We define the counterfactual model as a transition network
$\Phi_{\theta}$ that operates on the input patch token subset $M_t^{\mathrm{patch}} \subset M_t=\{m_k\}_{k=1}^{K}$. The intervention latent
and structured edit condition these tokens through cross-attention
\cite{jaegle2021perceiver}, allowing the network to predict how the spatial
field representation changes under the proposed intervention. The transition
is represented as a residual update:
\begin{equation}
\Delta M_t^{\mathrm{cf}}
=
\Phi_{\theta}
\left(
M_t^{\mathrm{patch}},
z_{\mathrm{cf}},
\hat{e}
\right),
\quad
M_t^{\mathrm{cf}}
=
M_t^{\mathrm{patch}}+\Delta M_t^{\mathrm{cf}}.
\nonumber
\end{equation}

Because the counterfactual environment is not physically observed, its scene
graph cannot be directly reconstructed or updated. We therefore encode
geometric and topological interventions through the structured edit $\hat{e}$
and represent their predicted effects solely using counterfactual patch tokens.
The transition network predicts intervention-conditioned residuals over the
factual patch tokens, yielding a spatial field representation for patch-wise
comparison between the factual and hypothetical states. The counterfactual model is trained using supervised intervention pairs from FLaME-Sim. The training objective combines a field-prediction loss that matches the decoded counterfactual field $\hat{\mu}^{\mathrm{cf}}$ to the ground truth $f_{\mathrm{gt}}^{\mathrm{cf}}$ and an intervention loss that supervises the edit type and parameters. Subtracting the same factual field $f_{\mathrm{gt}}^{0}$ from both fields leaves the prediction error unchanged. The combined objective is $1.5\mathcal{L}_{\mathrm{field}}+0.25\mathcal{L}_{\mathrm{edit}}$. At inference time, the intervention
encoder predicts $\hat{e}$ and $z_{\mathrm{cf}}$ directly from the question and
the factual memory. These representations condition the transition network,
which constructs the counterfactual memory before the LLM generates its answer.

\subsection{Grounding LLMs for Embodied Reasoning}
\label{sec:llm_grounding}

After pretraining the spatial memory and counterfactual model, we integrate the LLM using a memory adapter. This adapter pairs each memory token with a typed descriptor detailing its spatial role, hierarchy level, semantic label, support region, and regional field statistics, and then projects it into the LLM embedding space. This allows the LLM to distinguish the hierarchy within the memory tokens. Both factual and counterfactual tokens are projected through the same adapter
and augmented with learned state embeddings that distinguish the observed and
intervened states. The LLM is then conditioned on the question ($\mathcal{Q}_j$), the robot state ($b_{j,t}$), the factual memory ($\bar{M}_{j,t}$), and, when required, the counterfactual memory ($\bar{M}^{\mathrm{cf}}_{j,t}$), creating the model context ($\chi_{j,t}$).

At each interaction step, the LLM produces either a final answer or a sensing decision ($a_t\in\mathcal{A}$). A sensing decision selects a question-relevant support region from
the spatial memory. The low-level planner chooses a feasible measurement
location within that region and computes a collision-free path using map
traversability and A$^\star$ search. Thus, the LLM determines where additional
evidence is needed, while geometric waypoint generation and motion planning
are handled by deterministic modules.

While reaching the selected location, the robot collects measurements and RGB-D observations along its trajectory and updates the data plane, including GP posteriors and the scene graph. FLaME then reconstructs the hierarchical memory from
the updated data plane\footnote{For counterfactual
questions, the edited memory is regenerated from this updated factual memory.}. The LLM reasons over the revised memory and either requests a sensing action or produces the final answer. This loop continues until sufficient evidence is available or the sensing budget is
exhausted. At $L=10$, the agent must answer. We train the LLM on a set of $N$ embodied Q\&A episodes
$\{(\mathcal{Q}_j,a_j^\star)\}_{j=1}^{N}$ using terminal-answer supervision and an auxiliary sensing objective. The verified answer supervises the final interaction step, while intermediate
sensing actions are supervised using a soft target
$q^{\mathrm{IG}}_{j,t}(r)$. For each question, the candidate set
$\mathcal{R}_{j,t}$ is restricted to regions (rooms) whose evidence is required to
answer the query, as determined from its referenced entities by FLaME-Sim. We then obtain
$q^{\mathrm{IG}}_{j,t}(r)$ by normalizing standard GP information-gain scores
over these question-specific candidate regions
\cite{krause2008near,hollinger2014sampling}. Thus, question relevance determines
where sensing is considered, while information gain prioritizes the regions
expected to reduce posterior uncertainty within that set. FLaME-Sim derives these target regions from ground-truth metadata for training only. At inference, the model selects freely among all observed rooms. The LLM training objective is
\begin{equation}
\begin{aligned}
\mathcal{L}_{\mathrm{LLM}}
={}&-\sum_{j=1}^{N}\log p_{\Theta}
\!\left(a_j^\star\mid\chi_{j,l_j}\right)\\
&-\lambda_{\mathrm{n}}
\sum_{j=1}^{N}\sum_{t<l_j}\sum_{r\in\mathcal{R}_{j,t}}
q^{\mathrm{IG}}_{j,t}(r)
\log p_{\Theta}\!\left(\mathrm{N}(r)\mid\chi_{j,t}\right).
\end{aligned}
\nonumber
\end{equation}
Here, $l_j$ is the final interaction step,
$\mathrm{N}(r)$ denotes the action of navigating to region or room $r$, and
$\lambda_{\mathrm{n}}=0.5$ controls the sensing-action supervision. The
counterfactual memory is omitted for factual questions (when interventions are null).

\subsection{FLaME Simulator and Q\&A Generation}

\begin{figure}[t]
\centering
\includegraphics[width=\columnwidth]{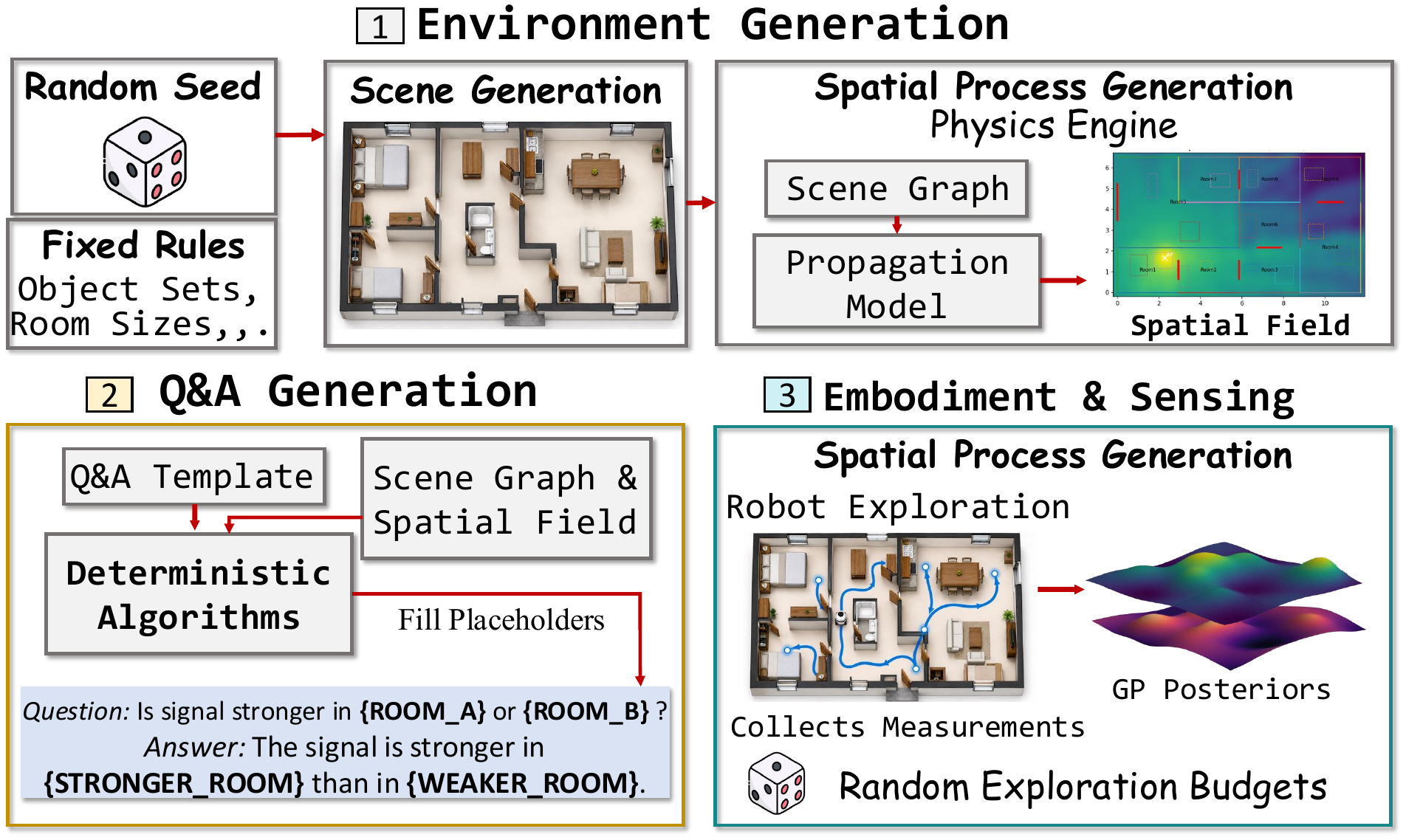}
\caption{FLaME-Sim generates diverse indoor WiFi environments with environment-specific Q\&A pairs.}
\label{fig:sim}
\end{figure}

Evaluating the spatial reasoning capabilities of language models is fundamentally bottlenecked by the scarcity of accurate, ground-truth Q\&A pairs that faithfully reflect the environments they describe. Recent works \citep{cheng2024spatialrgpt} address this challenge by proposing simulators that deterministically generate diverse spatial datasets, thereby providing the critical foundation needed for both robust evaluation and effective model fine-tuning. Inspired by these approaches, we introduce an embodied simulator FLaME-Sim  (as shown in Fig. \ref{fig:sim}) that can generate diverse indoor WiFi scenarios and scenario-specific Q\&A pairs and also enables agents to explore the environment, collect measurements, and construct scene graphs and spatial fields\footnote{The simulator also provides automated tools for navigation,
spatial estimation, embodied reasoning, and question answering.}.

\textbf{Environment Generation:} FLaME-Sim stochastically instantiates indoor environments based on fixed rules (for example, room adjacency and door connectivity) that adhere to typical household configurations. This process produces floorplans across three complexity levels (simple ($64\,\mathrm{m}^2$, 1 source), medium, and complex ($215\,\mathrm{m}^2$, 3 sources)) and is capable of yielding up to $112{,}214$ diverse scenes. Each generated scene comprises a scene graph and a ground-truth spatial field, $f$, which is rendered from source positions with the WiFi propagation model of \citet{ghanta2025mgprl}.

\textbf{Q\&A Generation:} For every environment, we draw from 450 human-written Q\&A pair templates spanning seven distinct question categories: descriptive, spatial, quantitative, uncertainty-awareness, explanatory, counterfactual, and physics-awareness. Each template is authored in five varying textual configurations that alter phrasing while preserving the underlying mathematical query. These templates contain both scene-based descriptors (e.g., rooms, doors, objects) and numerical placeholders (e.g., process values). Once these placeholders are bound to specific scene context, they are processed by human-written deterministic algorithms\footnote{All ground-truth Q\&A templates, text configurations, and algorithms are human-authored and verified against scenarios.} that extract the exact answer from ground-truth configurations.

\textbf{Embodiment \& Active Sensing:} Within each generated environment, an
embodied agent initially explores using a greedy information-gathering
algorithm \cite{hollinger2014sampling} with a randomized budget that spans under-sampled, efficiently
sampled, and well-sampled regimes (ranging from $t=20$ to $t=300$ samples). During this
phase, the agent collects the inputs including scene graph (collected with $87^\circ$ field of view and a $5\,\text{m}$ range) alongside spatial process measurements, which are subsequently used to generate spatial fields by GP regressor. Source nodes are automatically inserted into the scene graph from estimated local maxima of the GP posterior mean (which is updated at each step to provide explicit information about the source GP belief location). Furthermore, we provide tools ($\mathcal{A}$) for answering and room-level navigation. To reach a target room ($S_r$), a low-level planner ($\mathrm{Navigate}(S_r)$) uses map traversability and $A^*$ search to compute a collision-free path to a feasible measurement location. Upon arrival, the planner switches to a greedy information-gathering algorithm that actively selects locations with maximum uncertainty.

\section{Experimental Results \& Analysis}
\label{sec:experiments}
To rigorously demonstrate FLaME’s capabilities, we evaluate it within the domain of radio propagation. We study static 2D indoor WiFi fields, where walls, obstacles, and source locations shape the signal measured by the robot \cite{parasuraman2013spatial,haseeb2018wisture}. We first evaluate the performance of the hierarchical and counterfactual memory by comparing their decoded fields against the GP posterior and ground-truth edited fields, respectively. We primarily evaluate FLaME under the closed-loop embodied reasoning paradigm, where the robot can use tools ($\mathcal{A}$) to navigate and get additional observations before answering within the interaction limit of $L=10$.   For completeness, we also report the performance of fixed-evidence reasoning, where the robot reasons about the data without gathering additional evidence. We generate 4,000 training and 1,500 test scenarios\footnote{We report results across all test scenarios with unseen Q\&A templates, disjoint floorplans, and out-of-distribution physical parameters.}. We split the 450 templates into 225 training and 225 test templates, keeping all five paraphrases together. Each scenario uses one paraphrase per template. Evaluation scenarios are initialized with $t\in[20,300]$ samples to assess performance across sampling conditions.

\begin{table*}[t]
\centering
\small
\setlength{\tabcolsep}{1.1pt}
\begin{tabular*}{\textwidth}{@{\extracolsep{\fill}}lccc!{\vrule width 0.7pt}*{7}{c}@{}}
\toprule
\textbf{Method} & \multicolumn{3}{c!{\vrule width 0.7pt}}{\textbf{Aggregate Scores (0--100)}} &
\multicolumn{7}{c}{\textbf{Question Categories (Overall Score)}}\\
\cmidrule(lr){2-4}\cmidrule(lr){5-11}
& Overall & Numer. & Embod. & Descr. & Spatial & Quant. & Uncert. & Expl. & Physics & Counterf. \\
\midrule
GPT-5.5 + FP
& 41.1$\pm$2.8
& 44.3$\pm$3.3
& 30.4$\pm$4.2
& 55.9$\pm$3.0
& 44.6$\pm$3.1
& 42.7$\pm$3.3
& 38.5$\pm$4.0
& 34.6$\pm$4.0
& 39.4$\pm$3.6
& 32.0$\pm$5.0
\\

Opus 4.6 + FP
& 40.6$\pm$3.2
& 42.8$\pm$3.7
& 31.8$\pm$4.5
& 55.5$\pm$3.1
& 44.5$\pm$3.2
& 42.8$\pm$3.8
& 38.6$\pm$4.2
& 35.0$\pm$4.0
& 39.7$\pm$3.8
& 28.1$\pm$4.7
\\

FT Qwen 7B + FP
& 49.8$\pm$2.7
& 51.6$\pm$3.0
& 42.3$\pm$3.4
& 58.6$\pm$2.3
& 60.5$\pm$2.6
& 56.6$\pm$3.1
& 52.9$\pm$3.5
& 48.7$\pm$3.7
& 52.1$\pm$3.3
& 19.2$\pm$4.1
\\

FT Llama 70B + FP
& 51.7$\pm$2.3
& 52.4$\pm$2.6
& 40.8$\pm$3.0
& 60.9$\pm$1.9
& 66.2$\pm$2.2
& 57.4$\pm$2.7
& 57.0$\pm$3.1
& 50.2$\pm$3.3
& 51.5$\pm$2.9
& 18.7$\pm$3.8
\\

FT Qwen 7B + PT
& 55.8$\pm$2.2
& 55.8$\pm$3.1
& 48.8$\pm$3.2
& 61.8$\pm$2.5
& 67.7$\pm$3.0
& 63.0$\pm$2.7
& 61.8$\pm$3.8
& 55.5$\pm$4.1
& 60.4$\pm$3.0
& 20.4$\pm$3.9
\\

FT Llama 70B + PT
& 55.3$\pm$2.5
& 57.3$\pm$3.1
& 49.3$\pm$2.8
& 67.5$\pm$2.1\textsuperscript{*}
& 67.2$\pm$2.7
& 58.4$\pm$3.1
& 60.4$\pm$2.6
& 51.7$\pm$3.1
& 53.6$\pm$2.4
& 28.3$\pm$3.4
\\

FLaME + Qwen 7B
& 72.9$\pm$1.9\textsuperscript{*}
& 68.3$\pm$2.5\textsuperscript{*}
& 60.5$\pm$2.8\textsuperscript{*}
& 60.7$\pm$1.5
& \textbf{88.0$\pm$2.0}
& \textbf{80.5$\pm$2.5}
& \textbf{78.9$\pm$2.9}
& 66.4$\pm$3.0\textsuperscript{*}
& 70.4$\pm$2.3\textsuperscript{*}
& 65.4$\pm$3.7\textsuperscript{*}
\\

FLaME + Llama 70B
& \textbf{75.7$\pm$1.3}
& \textbf{78.9$\pm$1.6}
& \textbf{65.9$\pm$1.8}
& \textbf{72.8$\pm$0.9}
& 85.3$\pm$0.9\textsuperscript{*}
& 80.2$\pm$1.3\textsuperscript{*}
& 78.5$\pm$1.7\textsuperscript{*}
& \textbf{67.4$\pm$2.0}
& \textbf{71.5$\pm$1.4}
& \textbf{74.2$\pm$2.5}
\\

\midrule

\rowcolor{fixedgray}
FT Llama 70B + PT (Fixed)
& 40.3$\pm$3.2
& 41.0$\pm$3.2
& --
& 43.0$\pm$3.0
& 48.9$\pm$3.2
& 44.5$\pm$3.6
& 41.4$\pm$3.8
& 40.0$\pm$3.3
& 46.6$\pm$3.6
& 7.7$\pm$4.5
\\

\rowcolor{fixedgray}
FLaME + Llama 70B (Fixed)
& \textbf{62.6$\pm$1.2}
& \textbf{66.2$\pm$1.4}
& --
& \textbf{64.9$\pm$0.8}
& \textbf{68.5$\pm$1.1}
& \textbf{64.9$\pm$1.4}
& \textbf{57.4$\pm$1.7}
& \textbf{61.0$\pm$2.4}
& \textbf{61.3$\pm$1.7}
& \textbf{60.2$\pm$2.5}
\\

\midrule

\rowcolor{realworldblue}
FT Llama 70B + PT (Real)
& 45.1$\pm$1.1
& 41.2$\pm$1.2
& 37.8$\pm$5.0
& 49.9$\pm$3.9
& 53.3$\pm$2.2
& 45.0$\pm$1.1
& 41.6$\pm$2.7
& 42.1$\pm$2.1
& 49.1$\pm$2.9
& 11.7$\pm$7.8
\\

\rowcolor{realworldblue}
FLaME + Llama 70B (Real)
& \textbf{71.1$\pm$1.1}
& \textbf{76.2$\pm$1.4}
& \textbf{69.1$\pm$1.3}
& \textbf{76.1$\pm$2.1}
& \textbf{74.8$\pm$1.1}
& \textbf{70.9$\pm$1.2}
& \textbf{80.1$\pm$1.2}
& \textbf{67.7$\pm$1.0}
& \textbf{63.8$\pm$1.4}
& \textbf{64.3$\pm$1.5}
\\

\bottomrule
\end{tabular*}
\caption{Comparison of FLaME for embodied spatial-process reasoning in simulation and real-world experiments. \legendbox{white} Embodied simulation, \legendbox{fixedgray} fixed evidence in simulation, \legendbox{realworldblue} real-world trials. FT denotes fine-tuning. Scores are means $\pm$ standard deviations over five independent trials. Bold and * mark the best and second-best scores in each setting.}
\label{tab:combined_main_results}
\end{table*}

\begin{figure}[t]
\centering
\includegraphics[width=\columnwidth]{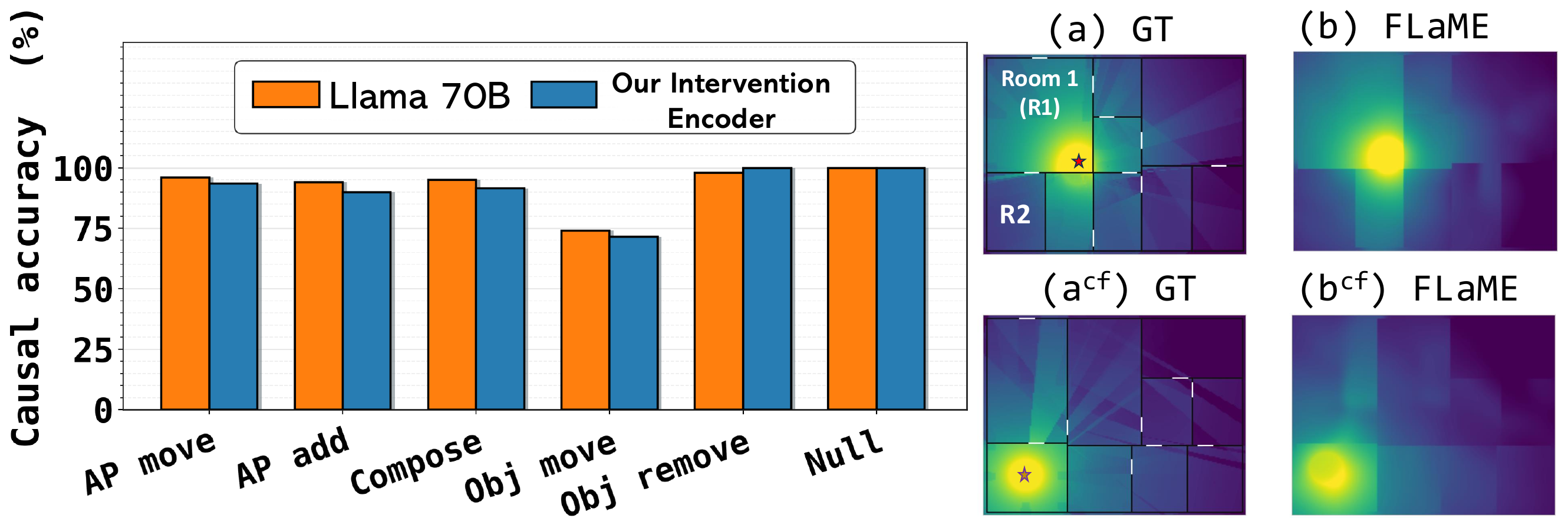}
\caption{(\textbf{Left}) Intervention classification accuracy for six selected cases. (\textbf{Right}) Ground-truth fields before (a) and after ($\mathrm{a}^{\mathrm{cf}}$) moving the source to Room 2 are paired with the FLaME reconstruction (b) and prediction ($\mathrm{b}^{\mathrm{cf}}$).}
\label{fig:SM_CF}
\end{figure}

\textbf{Baselines:} Most existing embodied spatial reasoning frameworks are not directly applicable to our setting. Due to the lack of baselines in reasoning of continuous spatial fields, we compare it against the standard LLMs (with the same prompting interface across all models) including Qwen 7B, Llama 70B, GPT-5.5 and Claude Opus 4.6 with two field representations: 1) Flattened GP Posteriors (FP), where the posterior maps are serialized as 1D numerical arrays; and 2) Patch Tokens (PT), where the posterior maps are divided into uniform spatial patches and each patch is projected into a token augmented with its position that preserves local field structure. To ensure a fair comparison, FLaME and all baselines are prompted with a task-role instruction, a description of the input data plane, the scene graph serialized in JSON, one representative scene with five example Q\&A pairs, and detailed embodied action instructions. Furthermore, to compare FLaME with learned variants, we fine-tune Qwen and Llama on the same Q\&A pairs and objective as FLaME, but exclude hierarchical and counterfactual memory.

Although the ground-truth Q\&A pairs target deterministic facts, the models generate free-form answers, necessitating an LLM-based evaluation. Following established LLM-as-a-judge protocols \citep{liu2023g,zheng2023judging}, we use a blinded GPT-4 judge (temperature $0$) with a fixed $0$--$10$ rubric to score all free-form predictions against ground-truth answers. The judge's scores have a Spearman correlation of $0.81$ with human ratings on 1,100 responses from 10 environments. Across six categories excluding explanations, deterministic checks give 74.6\% accuracy for FLaME and 53.7\% for PT with Llama 70B. We rescale judge scores to 0--100.
We grade responses across three metrics: 1) The overall score measures whether the generated answer reaches the correct conclusion and aligns fully with the ground-truth evidence. 2) The numerical score assesses performance on questions requiring explicit numerical values or comparisons, ensuring output falls within predefined tolerance limits. 3) The embodied score weights overall answer score by a normalized interaction-efficiency penalty, computed as $A_i/(1+\lambda l_i/L)$, where $A_i$ is answer quality, $l_i$ is the number of sensing actions, $L=10$ is the maximum budget, and $\lambda=0.5$ controls the efficiency penalty.\looseness=-1\relax

\subsection{Spatial Memory \& Counterfactual Field}
\label{sec:memory_reconstruction_results}

FLaME reconstructed the GP posterior mean with an average RMSE of 1.41 dB. This represents a 25.4\% improvement over the unordered baseline of 1.89 dB and outperforms the uniform token approach at 2.10 dB, preserving localized peaks, room gradients, and structural discontinuities (Fig.~\ref{fig:SM_CF}). Since no prior method directly predicts counterfactual fields from a question, we evaluated the counterfactual model's ability to classify and predict counterfactual fields under physical interventions, as shown in Fig.~\ref{fig:SM_CF}. We evaluated how accurately the query latent $z_{\text{cf}}$ captures intended interventions across 12,500 questions and 20 intervention classes. To test whether counterfactual reasoning requires a dedicated large model, we benchmarked the encoder against Llama 70B, which classified instances using question text and class descriptions. Llama 70B was 4.8 percentage points (pp) more accurate (93.4\% vs.\ 88.6\%) but required 1,240\,ms for classification alone, compared to 8\,ms for the encoder. Additionally, null interventions measure baseline spatial memory performance by directly comparing unmodified cases against FLaME-Sim ground-truth fields. Finally, we compared predicted counterfactual fields against exact FLaME-Sim ground-truth fields and a uniform-patch baseline that uses the same transition network $\Phi_{\theta}$  and structured intervention inputs as FLaME but replaces the hierarchical memory with uniform patch tokens. FLaME achieved an average RMSE of 2.22 dB across all non-null interventions, outperforming the uniform-patch baseline (3.26\,dB) by 32\%.\looseness=-1\relax

\begin{figure*}[t]
\centering
\includegraphics[width=178mm]{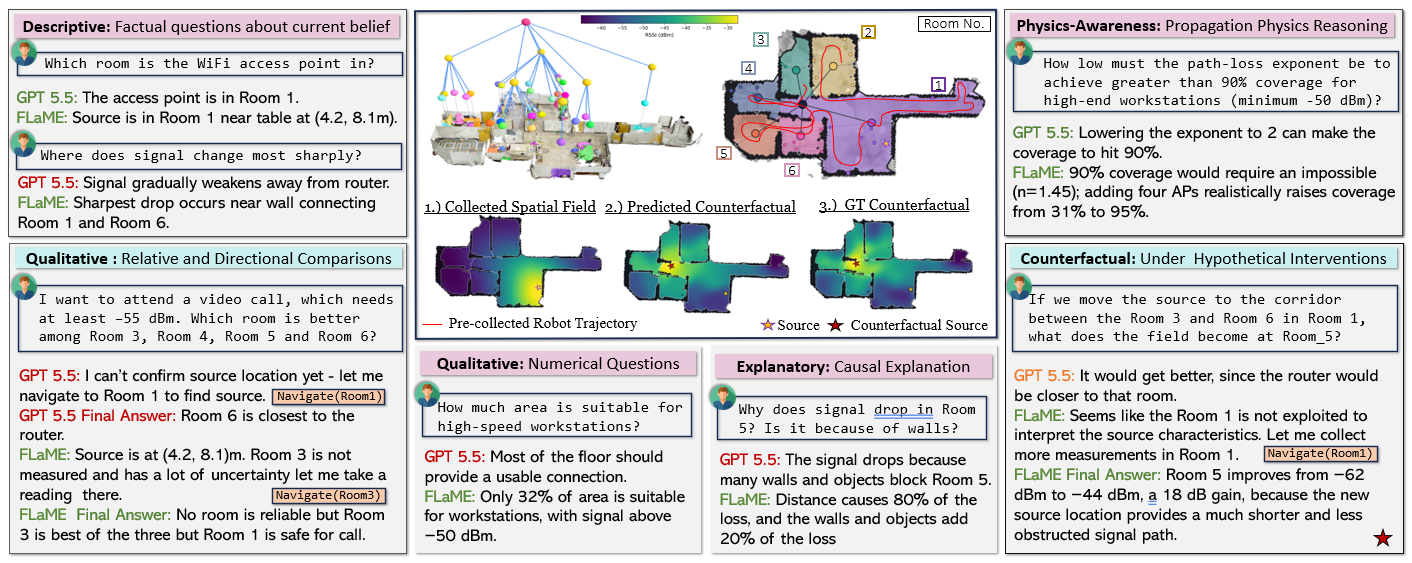}
\caption{Illustrative GPT-5.5 and FLaME responses ($t=50$, six rooms). FLaME fails the video-call task by recommending Room 1 outside the requested set. Table~\ref{tab:combined_main_results} uses Llama 70B + PT as the real-world baseline.}
\label{fig:real_world}
\end{figure*}

\subsection{Evaluation of Spatial Process Reasoning}
\label{sec:reasoning_results}

Table~\ref{tab:combined_main_results} compares the performance of FLaME against baseline LLMs (including FP, PT, and fine-tuned variants) across both simulated and real-world environments, given the same initial evidence. Proprietary models reveal a stark divergence between linguistic fluency and embodied spatial reasoning. Although GPT-5.5 and Opus 4.6 achieve strong descriptive scores (55.9 and 55.5), they struggle significantly with embodied reasoning (30.4 and 31.8).  While patch token (PT) baselines slightly outperform their flat posterior (FP) counterparts by preserving local neighborhoods and field variations better than 1D serialization, their uniform patches fail to explicitly capture environmental structure. With fine-tuning and the same flattened posteriors, Qwen 7B and Llama 70B score 49.8 and 51.7, respectively. Switching from FP to PT improves their scores by 6.0 and 3.6 points.

Across matched backbones, FLaME improves the overall score by 18.8 percentage points on average: from 55.8 to 72.9 with Qwen 7B and from 55.3 to 75.7 with Llama 70B. These gains are achieved because FLaME explicitly models all regions, including the undersampled and boundary regions, and associates continuous field patterns. To isolate the effect of hierarchy, we retain both encoders and compare flat and hierarchical supports at a matched budget of 118 tokens. With Llama 70B, the flat variant scores 66.4, while hierarchical supports with parent-child consistency score 75.7, a gain of 9.3 points. Computationally, FLaME compresses 32,768 GP posterior values into an average of 118 memory tokens of dimension 256, compared to 54 PT tokens. Including textual descriptors, the complete context averages 7,990 tokens for FLaME and 1,986 for PT. Per-action latency increases by 11.0\% for factual and 18.2\% for counterfactual questions. Increasing PT to 118 tokens changes its score only from 55.3 to 55.6.\looseness=-1\relax

\textbf{Counterfactual reasoning} exhibits the largest performance gap in evaluation. Proprietary models score 28.1--32.0 points and fine-tuned baselines score 18.7--28.3 using only factual data. FLaME with Llama 70B achieves 74.2 points by explicitly conditioning on the predicted intervention state, a 45.9 pp improvement over the strongest fine-tuned baseline. Without explicit counterfactual modeling, FLaME scores 32.3. With the same transition architecture and structured edits, uniform patches score 51.3. With fixed evidence, FLaME scores 60.2, rising to 74.2 with active sensing.

\textbf{Evaluating Sensing Decisions:}
We evaluate FLaME’s embodied action selection against a greedy information-gathering baseline under the same maximum interaction budget of $L=10$. FLaME uses the LLM to select a query-relevant target region, after which the same low-level planner greedily samples high-uncertainty locations within that region; in contrast, the baseline applies greedy uncertainty sampling over the entire environment without region-level guidance. FLaME improved the embodied score by 28\% compared to the baseline, while requiring 39\% fewer measurements and a 42\% reduction in travel distance. With greedy sensing restricted to rooms in the question, the embodied score rises from 51.5 to 58.8. FLaME scores 65.9 with 43 measurements and 22.3\,m of travel versus 52 and 27.9\,m for this control.\looseness=-1\relax

\subsection{Real-World Demonstrations}
To assess FLaME’s practicality and adaptability, we conducted experiments in three scenarios with five trials each and 12 questions per trial (180 physical episodes per system) in a $22\,\mathrm{m}\times11\,\mathrm{m}$ laboratory containing 9 rooms and 3 WiFi sources. The scenarios differ in the initially available data plane: empty ($\mathcal{P}_{0}$, $t=0$, 4 rooms, and even $G_t = \varnothing$), under-sampled ($\mathcal{P}_{50}$, $t=50$, 6 rooms), and well-sampled ($\mathcal{P}_{150}$, $t=150$, 8 rooms). A TurtleBot2e explores the environment while collecting WiFi Received Signal Strength Indicator (RSSI) measurements and RGB-D observations. The RGB-D stream is processed using RTABMap \cite{labbe2019rtab}, SAM 3 \cite{carion2025sam}, and ConceptGraphs \cite{gu2024conceptgraphs} to construct the semantic scene graph. We perform extensive sampling to obtain dense ground-truth spatial fields (from 3 sources) for evaluating the fields reconstructed and predicted from spatial memory and the counterfactual model. Both FLaME and the baseline (fine-tuned Llama 70B + PT) are pretrained exclusively on simulated data.

Across $\mathcal{P}_{50}$ and $\mathcal{P}_{150}$ scenarios, the hierarchical spatial memory achieves an overall RMSE of $1.51\pm0.2$ dB against the ground truth, closely matching the simulation performances. Furthermore, across five counterfactual interventions involving changing or adding a source, opening or closing doors, and the null intervention, the model achieves an average RMSE of $2.35\pm0.25$\,dB, which is 7.3\% above the matched simulated subset (2.19\,dB). We demonstrate the real-world results of the baseline and FLaME in Table~\ref{tab:combined_main_results}.  In embodied reasoning evaluation, the fine-tuned baseline remains substantially below FLaME despite performing comparatively well on descriptive questions. FLaME improves the overall answer-quality score from $45.1$ to $71.1$, corresponding to a $57.6\%$ relative gain, while the baseline performs particularly poorly on embodied reasoning, suggesting that its sensing actions are less effectively targeted. We also evaluate robustness as the observed area and initial sampling density vary within the same building. As scenarios scale from four to eight rooms, the baseline’s overall score drops by 22.1\% (from 50.3 to 39.2), whereas FLaME degrades by only 4.3\% (from 72.4 to 69.3). This indicates that flat patch-token representations struggle with growing spatial complexity, while FLaME’s hierarchical memory effectively preserves information across scales. The performance gap peaks in counterfactual reasoning, where FLaME achieves 64.3 compared to the baseline’s 11.7 points. Fig.~\ref{fig:real_world} shows that on real-world questions ($\mathcal{P}_{50}$), the comparison model relies on generic propagation priors, while FLaME grounds each answer in its spatial beliefs and issues question-relevant actions to resolve uncertainty before answering.\looseness=-1\relax

\section{Conclusion}
\label{sec:conclusion}

In this paper, we introduced FLaME, a novel framework designed to ground LLMs for embodied reasoning over partially observed spatial processes. By unifying a hierarchical spatial memory with a counterfactual reasoning engine inside a language-model interface, FLaME addresses a foundational bottleneck in learned physical reasoning systems. To support this paradigm, we created FLaME-Sim, a procedural simulator capable of generating rich, physics-grounded scenarios paired with ground-truth Q\&A pairs and embodiment interfaces.
In simulation, FLaME outperforms the strongest proprietary and fine-tuned baselines by 34.6 and 19.9 percentage points, respectively. Crucially, FLaME improves the counterfactual score by 45.9 percentage points over fine-tuned Llama 70B + PT. We plan to build on and extend the framework to complex spatio-temporal processes, empowering embodied agents to reason over multimodal distributions.

\bibliography{aaai2027}

\clearpage
\setlength{\tabcolsep}{3.6pt}
\renewcommand{\arraystretch}{1.04}
\setlength{\emergencystretch}{1.5em}
\setcounter{section}{0}
\setcounter{secnumdepth}{2}
\setcounter{figure}{0}
\setcounter{table}{0}
\setcounter{equation}{0}
\def\title#1{\def\supplementtitle{#1}}
\def\author#1{\def\supplementauthor{#1}}
\def\affiliations#1{}
\def\date#1{}
\ifaaai
  \let\addcontentsline\originaladdcontentsline
  \addtocontents{toc}{\protect\setcounter{tocdepth}{2}}
  \makeatletter
  \def\tableofcontents{\section*{\contentsname}\@starttoc{toc}}
  \makeatother
  \def\maketitle{\twocolumn[{\supplementheading}]}
\else
  \onecolumn
  \addtocontents{toc}{\protect\setcounter{tocdepth}{2}}
  \pdfbookmark[0]{Supplementary Material}{supplement}
  \let\maketitle\supplementheading
\fi

\title{%
  \Large Supplementary Material for\\[2pt]
  \normalsize
  \textit{%
    FLaME: Grounding Large Language Models for Embodied
    Reasoning of Spatial Processes%
  }%
}

\author{}
\affiliations{}
\date{}
\maketitle
\begin{center}
\begin{minipage}{0.94\columnwidth}
\small
This supplementary material provides additional details that were omitted from the main paper due to space constraints. In particular, it expands the methodological components required to reproduce FLaME and clarifies key design choices related to Gaussian Process field estimation, hierarchical spatial memory, counterfactual prediction, language model grounding, and closed loop active sensing. It also presents a detailed description of FLaME-Sim, including environment generation, scene and spatial field construction, intervention modeling, and deterministic question and answer generation. Finally, the supplement provides the complete experimental setup, training configurations, prompt templates, evaluation protocols, implementation details, additional results, and ablation studies.
\end{minipage}
\end{center}

\vspace{0.5em}
\begingroup
\small
\setcounter{tocdepth}{2}
\tableofcontents
\endgroup
\vspace{1em}

\clearpage

\section{Additional Methodology Details}
\label{sec:additionalmethod}

\subsection{Problem Formulation and Method Overview}
\label{sec:problem}

The FLaME defines an embodied agent that reasons about a latent scalar field over a planar environment. At interaction step $t$, the agent receives a natural language question or task $\mathcal{Q}$, a probabilistic field estimate ($\mu_t,\sigma_t^2$), a semantic scene graph $G_t$, and a robot  state $b_t$. The information available to the agent is summarized by: 
\begin{equation}
\mathcal{P}_t=(G_t,\mu_t,\sigma_t^2),
\qquad
b_t=(T_t,\kappa_t),
\end{equation}
where $G_t=(V_t,E_t)$ is the current scene graph, $\mu_t$ and $\sigma_t^2$ are the posterior mean and variance of the spatial field, $T_t\in\SE(2)$ is the robot pose, and $\kappa_t$ is the remaining interaction budget. The agent constructs factual memory $M_t$ and, when required by the question, counterfactual memory $M_t^{\mathrm{cf}}$. The large language model (LLM) context is
\begin{equation}
\chi_t=(\mathcal{Q},b_t,\bar M_t,\bar M_t^{\mathrm{cf}}),
\end{equation}
where the counterfactual term is omitted for factual questions. The high level action is either $\operatorname{Navigate}(r)$ for a currently available region $r$ or $\operatorname{Answer}(\hat a)$. A deterministic planner converts a region decision into collision free waypoints, collects new observations, updates the data plane, and reconstructs memory. This separation allows the language model to decide what evidence is needed without requiring it to perform geometric planning. The implementation uses one shared world frame for mapping, scene graph entities, field rasters, source hypotheses, robot poses, and intervention parameters. Every region token stores its support in this frame.

\subsection{Gaussian Process for Spatial Field Estimation}
\label{sec:gp}
FLaME uses Gaussian Processes (GPs) to model a latent spatial process
$f:\Omega\rightarrow\mathbb{R}$ over a region $\Omega\subset\mathbb{R}^2$.
The GP converts sparse point measurements
$\mathcal{D}_t=\{(x_i,y_i)\}_{i=1}^{t}$
into a continuous probabilistic estimate of the spatial field and its
associated uncertainty. This representation is crucial for understanding how
the observed phenomenon varies throughout the region. The latent field is modeled using an isotropic squared exponential covariance
function:
\begin{equation}
k(x,x')
=
\sigma_f^2
\exp\left(
-\frac{\lVert x-x'\rVert_2^2}{2\ell^2}
\right),
\end{equation}
where $\sigma_f^2$ denotes the signal variance and $\ell$ controls the spatial
correlation length. Given the measurements $\mathcal{D}_t$ and a query set
$X_*$, the posterior mean and covariance are computed as
\begin{align}
\mu_t(X_*)
&=
m(X_*)
+
K_{*t}
\left(K_{tt}+\sigma_n^2 I\right)^{-1}
\left(y_t-m(X_t)\right),
\\
\Sigma_t(X_*)
&=
K_{**}
-
K_{*t}
\left(K_{tt}+\sigma_n^2 I\right)^{-1}
K_{t*},
\end{align}
where $m(\cdot)$ is the GP prior mean, $\sigma_n^2$ is the observation noise
variance, and $y_t=[y_1,\ldots,y_t]^\top$. The posterior mean
$\mu_t(X_*)$ provides the estimated spatial field, while
\begin{equation}
\sigma_t^2(X_*)=\operatorname{diag}\!\left(\Sigma_t(X_*)\right)
\end{equation}
quantifies the epistemic uncertainty induced by sparse observations.
Together, $\mu_t$ and $\sigma_t^2$ form the probabilistic spatial belief stored
in the data plane $\mathcal{P}_t=(G_t,\mu_t,\sigma_t^2)$.

\begin{table}[t]
\centering
\caption{Gaussian Process and raster configuration used in all experiments.}
\label{tab:gpconfig}
\small
\begin{tabularx}{\linewidth}{@{}lX@{}}
\toprule
Item & Configuration \\
\midrule
Covariance & squared exponential \\
Initial length scale & 1.0 m \\
Initial signal standard deviation $\sigma_f$ & 10 dB \\
Initial noise scale & 2 dB \\
Hyperparameter update & marginal likelihood every 25 new observations \\
Ground-truth and evaluation raster & $512 \times 512$ \\
Field-encoder input raster & $128 \times 128$, two channels \\
Maximum GP support points & 300 \\
Numerical jitter & $10^{-5}$ \\
Measurement thinning & 0.15 m minimum spacing \\
Source peak radius & 0.75 m \\
Source merge radius & 1.0 m \\
\bottomrule
\end{tabularx}
\end{table}

The complete GP and raster configuration is listed in Table~\ref{tab:gpconfig}. The GP posterior is evaluated on a $512 \times 512$ grid, which is used for memory-reconstruction evaluation and
deterministic reasoning. Before being passed to the field encoder, the mean and log-variance channels are downsampled to $128 \times 128$ using area-average pooling. The decoded memory output is subsequently upsampled to $512 \times 512$ for evaluation. A constant mean equal to the median of the current measurements is removed before fitting and added back after prediction. This treatment is stable when the first observations are collected in a weak signal region. Hyperparameters are initialized with $\ell=1.0$ m, $\sigma_f=10$ dB, and $\sigma_n=2$ dB. They are optimized by marginal likelihood after the first 20 observations and then every 25 additional observations. Optimization is constrained to $\ell\in[0.25,8.0]$ m, $\sigma_f\in[1,30]$ dB, and $\sigma_n\in[0.5,8]$ dB. A numerical jitter of $10^{-5}$ is added to the covariance diagonal. The posterior is evaluated on a $512\times512$ grid covering the traversable floor area. Mean and variance therefore contribute $2\times512\times512$ scalar values before compression. Invalid cells outside the map are masked. The field encoder (explained in next section) receives
\begin{equation}
X_t^{\mathrm{field}}=\left[\tilde\mu_t,\log(\tilde\sigma_t^2+10^{-6})\right],
\end{equation}
where each channel is standardized using statistics computed from the training scenes. The logarithm compresses the uncertainty range and preserves its ordering. The posterior variance is treated as epistemic uncertainty under the chosen GP model, not as a probability that an answer is correct.

\subsubsection{Online Update and Source Hypotheses: } During a navigation action, RSSI measurements are recorded at 2 Hz and are spatially thinned so that retained points are at least 0.15 m apart. This prevents long straight trajectories from dominating the covariance matrix. When more than 300 observations are available, the implementation retains all recent measurements and applies farthest point sampling to older measurements, preserving a maximum of 300 GP support points. This gives bounded update cost while maintaining coverage of the explored environment. Candidate source nodes are estimated from local maxima of the posterior mean. These source nodes are hypotheses derived from the same observations available to all methods. They are not simulator source annotations. The baseline and FLaME receive identical source hypotheses in every comparison.

\subsection{Hierarchical Spatial Memory}
\label{sec:memory}

\subsubsection{Graph Attention Scene Encoder: }

The scene encoder represents each graph node with its semantic label, centroid, two dimensional extent, observation count, and confidence. The semantic label is embedded by a frozen 384 dimensional sentence encoder and projected to 256 dimensions. Geometric attributes are normalized by the map bounds and projected by a two layer multilayer perceptron. The combined node feature is processed by three relation aware graph attention layers \cite{li2019relation}. Each layer has four attention heads, hidden dimension 256, residual connections, layer normalization, and dropout 0.1. Edge labels for adjacency, containment, proximity, and connectivity are embedded and used to modulate attention logits.

\noindent \subsubsection{Convolutional Field Encoder:} The field encoder processes the two posterior channels using four convolution blocks with channel widths $32,64,128,256$. The first three blocks use $3\times3$ kernels, stride 2, group normalization, and GELU activation. The final block uses stride 1. The resulting $16\times16$ feature map is projected to 256 dimensions. Each field feature receives a two dimensional sinusoidal position encoding defined in the shared world frame.
\subsubsection{Hierarchy, Token Supports and Descriptors:}  To support diverse reasoning tasks efficiently, the memory avoids a fixed image grid and instead partitions the scene into six functional token types:
\begin{itemize}
    \item \textbf{Global \& Room:} Summarize the full map and semantic rooms to provide stable reasoning anchors.
    \item \textbf{Patch:} Preserve local spatial variation using approximately $1.5\,\mathrm{m}$ square grids.
    \item \textbf{Boundary:} Separate structural gradients via a $0.35\,\mathrm{m}$ band around walls and doors.
    \item \textbf{Object:} Connect field changes to specific entities (persistent footprints $>0.15\,\mathrm{m}^2$).
    \item \textbf{Epistemic:} Expose localized uncertainty (regions exceeding the room's 80th percentile posterior variance; components $<0.25\,\mathrm{m}^2$ are merged or removed).
\end{itemize}

For each support region $\Omega_k$, the scene feature $h_k$ is attention-pooled from overlapping graph nodes, while $F_k$ represents the field features localized within $\Omega_k$. A two-layer, four-head cross-attention module outputs the 256-dimensional token $m_k$:
\begin{equation}
m_k=\operatorname{CrossAttn}(h_k,F_k,F_k).
\end{equation}

Tokens are enriched with a typed descriptor detailing geometric, semantic, and statistical properties (e.g., centroid, extent, uncertainty bounds). These scalars are embedded via a two-layer multilayer perceptron, added to the token, and projected into the language model space. Token counts scale dynamically with scene complexity, averaging 118 tokens (compared to 54 uniform tokens in the PT baseline). A deterministic priority rule caps the memory at 160 tokens: Global and Room tokens are unconditionally retained, followed by Epistemic, Boundary, Object, and Patch tokens (ranked by area $\times$ posterior variance). Truncation is exceedingly rare, occurring in less than $3\%$ of complex scenes and never in simpler ones.

\subsection{Memory Construction at Inference}
\label{sec:memoryinference}

Rather than relying on a recurrent state, memory is rebuilt after every update, following the procedure in Algorithm~\ref{alg:memorybuild}. This prevents stale token geometry when the scene graph evolves and ensures all factual and counterfactual reasoning uses the most current field estimate. For efficiency, raster features are computed just once per interaction. Support masks then pool this single shared feature map across all token types, keeping the computational overhead approximately linear with the number of tokens.

\begin{algorithm}[t]
\caption{Hierarchical memory construction.}
\label{alg:memorybuild}
\begin{algorithmic}[1]
\Require graph $G_t$, posterior raster $[\mu_t,\sigma_t^2]$, valid map mask
\State encode graph nodes and relations
\State encode mean and log variance raster
\State create global and observed room supports
\State subdivide rooms into local patch supports
\State create wall and door boundary supports
\State create persistent object supports
\State extract connected high uncertainty supports
\For{each support $\Omega_k$}
  \State pool overlapping graph features into $h_k$
  \State collect positional field features $F_k$
  \State compute token $m_k$ by cross attention
  \State attach type, parent, geometry, and field statistics
\EndFor
\State apply deterministic token priority if the limit is exceeded
\State \Return factual memory $M_t$
\end{algorithmic}
\end{algorithm}

\subsubsection{Spatial Memory Training Objective: }
\label{sec:memory_objective}

We pretrain the hierarchical spatial memory using three complementary
objectives. The reconstruction objective preserves the probabilistic field
information encoded by the memory. The alignment objective associates the
scene representation of each spatial support with the field representation
extracted from the same support. The hierarchy objective maintains consistency
between representations at adjacent spatial scales. The complete objective is
\begin{equation}
\mathcal{L}_{\mathrm{mem}}
=
\mathcal{L}_{\mathrm{rec}}
+
\lambda_{\mathrm{align}}\mathcal{L}_{\mathrm{align}}
+
\lambda_{\mathrm{hier}}\mathcal{L}_{\mathrm{hier}},
\end{equation}
where $\lambda_{\mathrm{align}}=0.2$ and
$\lambda_{\mathrm{hier}}=0.1$ in all experiments.

\paragraph{Posterior Reconstruction:} A lightweight decoder reconstructs the posterior mean and log variance from
the complete memory $M_t$. The reconstruction loss is
\begin{equation}
\mathcal{L}_{\mathrm{rec}}
=
\left\|\hat{\mu}_t-\mu_t\right\|_1
+
\beta_{\sigma}
\left\|
\widehat{\log(\sigma_t^2+\epsilon)}
-
\log(\sigma_t^2+\epsilon)
\right\|_1,
\end{equation}
where $\beta_{\sigma}=0.5$ balances mean and uncertainty reconstruction, and
$\epsilon$ provides numerical stability. This objective ensures that memory
compression preserves both the estimated field and its epistemic uncertainty.

\paragraph{Scene Context and Spatial Belief Alignment: }
For each support $\Omega_k$, the scene encoder produces a structural feature
$h_k$, while the field encoder produces a pooled local feature
$\bar{\phi}_k$ from the raster cells contained in $\Omega_k$. We project and
normalize these features as
$z_k^{\mathrm{s}}=\operatorname{norm}(g_{\mathrm{s}}(h_k))$ and
$z_k^{\mathrm{f}}=\operatorname{norm}(g_{\mathrm{f}}(\bar{\phi}_k))$.
Following standard contrastive representation alignment
\cite{song2020multi, radford2021learning}, supports from the same
region form positive pairs, while other supports in the batch form negative
pairs:
\begin{align}
\mathcal{L}_{\mathrm{align}}
=
-\frac{1}{2K}\sum_{k=1}^{K}
\Bigg[
&\log
\frac{
\exp\!\left((z_k^{\mathrm{s}})^\top z_k^{\mathrm{f}}/\tau\right)
}{
\sum_{\ell=1}^{K}
\exp\!\left((z_k^{\mathrm{s}})^\top z_\ell^{\mathrm{f}}/\tau\right)
}
\nonumber\\
+
&\log
\frac{
\exp\!\left((z_k^{\mathrm{f}})^\top z_k^{\mathrm{s}}/\tau\right)
}{
\sum_{\ell=1}^{K}
\exp\!\left((z_k^{\mathrm{f}})^\top z_\ell^{\mathrm{s}}/\tau\right)
}
\Bigg],
\end{align}
where $\tau=0.07$ is the contrastive temperature. This symmetric objective
encourages the scene and field encoders to describe the same spatial support
consistently without forcing unrelated regions to share a representation.

\paragraph{Hierarchical Consistency: }
Let $\mathcal{P}$ denote the set of memory tokens with at least one immediate
child, and let $\mathcal{C}(p)$ denote the children of parent token $p$. The
normalized contribution of child $c$ is
$\alpha_{pc}=|\Omega_c|/\sum_{c'\in\mathcal{C}(p)}|\Omega_{c'}|$, where
$|\Omega_c|$ is the area of its spatial support. The hierarchy loss is
\begin{equation}
\mathcal{L}_{\mathrm{hier}}
=
\frac{1}{|\mathcal{P}|}
\sum_{p\in\mathcal{P}}
\left\|
g_{\mathrm{h}}(m_p)
-
\sum_{c\in\mathcal{C}(p)}
\alpha_{pc}\,g_{\mathrm{h}}(m_c)
\right\|_2^2,
\end{equation}
where $g_{\mathrm{h}}$ is shared across all token types. This objective makes
each coarse representation agree with the area weighted summary of its
immediate children while allowing child tokens to retain local information.
For example, a room token is constrained by its patch, boundary, object, and
epistemic children, while the global token is constrained by the room level
representations.

Together, these objectives preserve the continuous posterior, align geometric
context with local field evidence, and maintain consistency across spatial
scales. They are used to initialize the memory representation before the
memory encoder and language adapter are updated jointly during embodied
question answering training.

\subsection{Counterfactual Model}
\label{sec:counterfactual}

\subsubsection{Intervention Representation: }

The intervention encoder converts the natural language question $\mathcal{Q}$ and factual memory into a discrete edit type and continuous parameters,
\begin{equation}
(\hat e,z_{\mathrm{cf}})=\mathcal{E}_{\mathrm{edit}}(\mathcal{Q},M_t),
\qquad \hat e=(\hat u,\hat\theta).
\end{equation}
The encoder uses the question representation as a query over factual memory, followed by two transformer layers with width 256 and four attention heads. The classification head predicts one of 20 edit classes, including the null class. Type specific heads predict source identity, object identity, room identity, position, power, material, scale, or topology parameters. All the continuous positions are normalized by map's dimensions (in current data plane) and the scalar edits are normalized by their valid simulator range.

\subsubsection{Considered Intervention Classes: }
\label{sec:intervention_classes}

We predefine an intervention space of 20 parametric, geometric, and topological changes, with the complete vocabulary provided in Table~\ref{tab:interventions}. Each intervention is represented as
$\hat e=(\hat u,\hat\theta)$, where $\hat u$ denotes the intervention class and $\hat\theta$ contains its required parameters. Parametric interventions
modify process or material properties, geometric interventions alter the pose or extent of existing entities, and topological interventions add, remove, open, or close entities. A null intervention retains the factual memory and bypasses the counterfactual transition.

\subsubsection{Transition Network: }
The transition network operates on factual patch tokens because patch supports provide a common spatial basis before and after an edit. A learned intervention token combines the discrete edit embedding, normalized parameters, and latent $z_{\mathrm{cf}}$. Four transformer blocks with eight attention heads and feed forward width 1024 update the patch sequence. The network predicts a residual: 
\begin{equation}
\Delta M_t^{\mathrm{cf}}=\Phi_{\theta}(M_t^{\mathrm{patch}},z_{\mathrm{cf}},\hat e),
\qquad
M_t^{\mathrm{cf}}=M_t^{\mathrm{patch}}+\Delta M_t^{\mathrm{cf}}.
\end{equation}
A shared field decoder maps factual and counterfactual patch tokens to raster fields. The objective of this transition network $\Phi_{\theta}$ is
\begin{equation}
\mathcal{L}_{\mathrm{cf}}=
\mathcal{L}_{\mathrm{field}}+0.5\mathcal{L}_{\mathrm{change}}+0.25\mathcal{L}_{\mathrm{edit}},
\end{equation}
where
\begin{align}
\mathcal{L}_{\mathrm{field}}&=\|\hat f_{\mathrm{cf}}-f_{\mathrm{gt}}^{\mathrm{cf}}\|_1,\\
\mathcal{L}_{\mathrm{change}}&=\|(\hat f_{\mathrm{cf}}-f_{\mathrm{gt}}^0)-(f_{\mathrm{gt}}^{\mathrm{cf}}-f_{\mathrm{gt}}^0)\|_1.
\end{align}
The edit loss combines class cross entropy with masked parameter losses. This design explicitly supervises the identity of the intervention and the spatial consequence of the intervention.

\begin{table*}[t]
\centering
\caption{The 20 predefined intervention classes used to generate
counterfactual training and evaluation pairs in \FLaMESim.}
\label{tab:interventions}
\scriptsize
\setlength{\tabcolsep}{3pt}
\renewcommand{\arraystretch}{1.04}
\begin{tabularx}{\textwidth}{@{}cllXX@{}}
\toprule
\textbf{Group} & \textbf{ID} & \textbf{Class}
& \textbf{Parameters} & \textbf{Operation} \\
\midrule

\multirow{5}{*}{Parametric}
& 1 & change power
& source identity, signed power change
& modify the transmitted power \\

& 2 & change carrier band
& source identity, target band
& modify band dependent propagation \\

& 3 & change path loss
& propagation exponent
& modify global distance attenuation \\

& 4 & change noise floor
& region identity, signed offset
& modify regional background conditions \\

& 5 & change material
& entity identity, target material
& modify local propagation properties \\

\midrule

\multirow{4}{*}{Geometric}
& 6 & move source
& source identity, target position
& relocate an existing source \\

& 7 & move barrier
& barrier identity, rigid transform
& change barrier position or orientation \\

& 8 & move object
& object identity, target pose
& relocate an existing object \\

& 9 & resize object
& object identity, scale or dimensions
& modify the object extent \\

\midrule

\multirow{10}{*}{Topological}
& 10 & add source
& position, power, carrier band
& insert a new source \\

& 11 & remove source
& source identity
& remove an existing source \\

& 12 & open door
& door identity
& apply the open door state \\

& 13 & close door
& door identity, material state
& apply the closed door state \\

& 14 & add door
& wall identity, segment, material
& create a door opening \\

& 15 & remove door
& door identity
& convert the door segment into wall \\

& 16 & add barrier
& endpoints, material, thickness
& insert an attenuating structure \\

& 17 & remove barrier
& barrier identity
& remove an existing structure \\

& 18 & add object
& category, position, footprint, material
& insert an object into the scene \\

& 19 & remove object
& object identity
& remove an existing object \\

\midrule

Null
& 20 & null
& none
& retain the factual memory and bypass the transition \\

\bottomrule
\end{tabularx}
\end{table*}

\subsubsection{Applicability of Counterfactual Model: }

The model predicts outcomes for simulator defined structured interventions. It does not establish causal identifiability from passive observations and is not presented as unrestricted causal discovery. Its role is to construct an alternative field belief that is consistent with an explicit intervention premise. Generalization is evaluated through disjoint floorplans, unseen edit parameter combinations, and out of distribution physical parameters.

\subsection{Grounding LLMs for Embodied Reasoning}
\label{sec:llmgrounding}

The memory adapter applies layer normalization and a two layer projection from 256 dimensions to the embedding width of the selected language model. Factual and counterfactual tokens use the same adapter and receive different learned state embeddings. The model input contains the task instruction, the question, robot state, serialized scene graph, one representative scene with five demonstrations, typed memory descriptors, and the projected memory tokens. The nonmemory text context is approximately 1,500 tokens.

To efficiently adapt the large language models, we utilize Low-Rank Adaptation (LoRA) \cite{hu2022lora} with a rank of 32, a scaling factor of 64, and a dropout rate of 0.05, specifically targeting the attention (query, key, value, and output) and feed-forward projection layers. While the base model relies on these lightweight updates, the memory adapter, action head, and stopping head undergo full fine-tuning to maximize task performance. To make training the large models (Llama 70B) computationally feasible, memory footprint is minimized by storing the frozen base weights in a 4-bit normalized floating-point (NF4) format, while all active computations are executed in bfloat16 precision. Finally, to guarantee consistent and reproducible results during evaluation, the model relies on deterministic decoding with the temperature strictly set to zero. The model emits one of two constrained actions:
\begin{lstlisting}[style=promptstyle]
{"action":"navigate","region_id":"<valid region>"}
{"action":"answer","answer":"<grounded response>"}
\end{lstlisting}
A parser rejects invalid region identifiers and reprompts once with the valid set. The same parser is applied to all learned baselines. At interaction limit $L=10$, the model is required to answer using the current evidence.

\subsubsection{Training Objective of LLM: }
\label{sec:sensing}

For training question $j$ at step $t$, deterministic question metadata identifies the set of regions whose evidence can affect the answer. Information gain is evaluated only inside this relevant set. The soft action target for learning sensing decisions is as follows: 
\begin{equation}
q_{j,t}^{\IG}(r)=
\frac{\exp(\IG_t(r)/0.2)}
{\sum_{r'\in\mathcal{R}_{j,t}}\exp(\IG_t(r')/0.2)}.
\end{equation}

The supervised learning objective for LLMs is:

\begin{align}
\mathcal{L}_{\mathrm{LLM}}={}&
-\sum_j\log p(a_j^\star\mid\chi_{j,l_j}) \\
&-0.5\sum_j\sum_{t<l_j}\sum_{r\in\mathcal{R}_{j,t}}
q_{j,t}^{\IG}(r) \\
&\hspace{18mm}\log p(\operatorname{Navigate}(r)\mid\chi_{j,t}).
\end{align}
Ground truth relevant regions are used only to construct training targets. During evaluation the model may select any observed semantic region. The flow of embodied reasoning is presented in Algorithm \ref{alg:closedloop}.

\begin{algorithm}[ht]
\caption{Closed loop embodied reasoning.}
\label{alg:closedloop}
\begin{algorithmic}[1]
\Require question $\mathcal{Q}$, data plane $\mathcal{P}_0$, state $b_0$, limit $L$
\For{$t=0$ to $L-1$}
  \State construct factual memory $M_t$
  \If{$\mathcal{Q}$ requires an intervention}
    \State infer $\hat e,z_{\mathrm{cf}}$ and construct $M_t^{\mathrm{cf}}$
  \EndIf
  \State obtain a constrained action from the language model
  \If{the action is an answer}
    \State \Return the answer
  \Else
    \State plan to the selected region and collect observations
    \State update the GP, scene graph, robot state, and memory
  \EndIf
\EndFor
\State return the final budget limited answer
\end{algorithmic}
\end{algorithm}

\begin{figure*}[t]
\centering
\includegraphics[width=168mm]{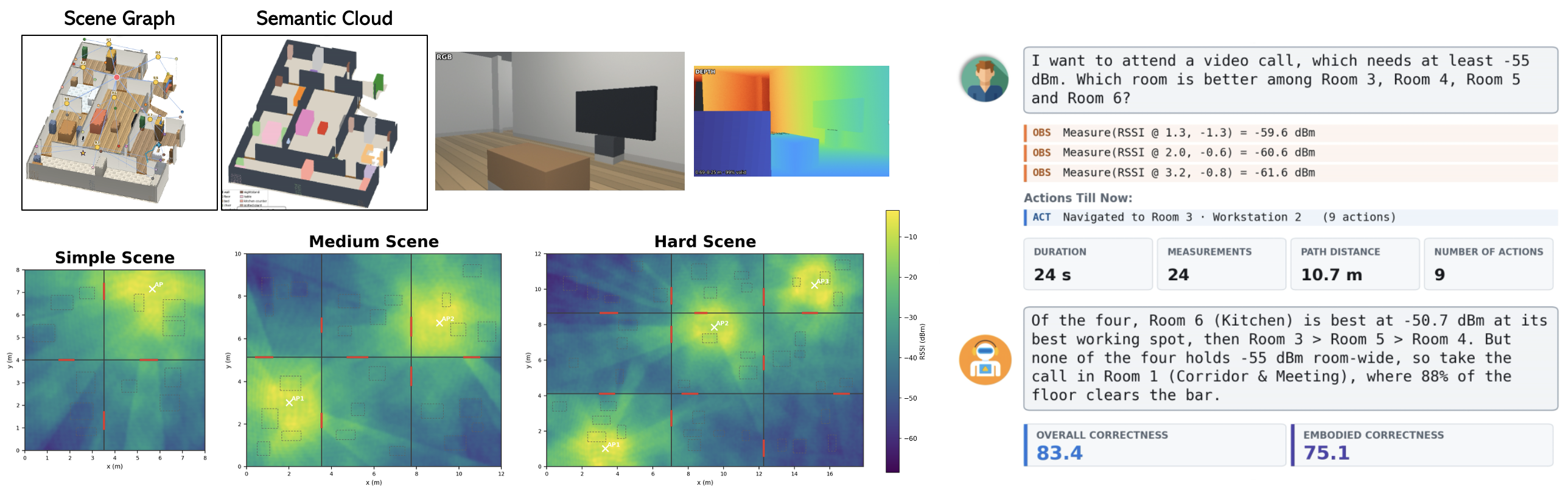}
\caption{Representative simulator complexity levels. The final visualization shows generated floorplans, scene graphs, dense physics fields generated by the propagation model. We also created a dashboard \textbf{(Right)} for each Q\&A for additional analysis. }
\label{fig:complexity}
\end{figure*}
\subsection{The FLaME Simulator}
\label{sec:simulator}

\subsubsection{Environment generation: }Building on the simulator overview in the main paper, this section describes the procedural rules and parameter ranges used to generate diverse yet physically valid scenes. FLaME-Sim first samples a room adjacency graph from predefined residential layouts. It then assigns room geometry, doors, objects, materials, sources, and robot start locations while enforcing connectivity, accessibility, nonoverlapping geometry, and valid door placement. Discrete structural choices are combined with continuous randomization of dimensions, source parameters, material properties, and measurement noise. This procedure yields 112,214 distinct structural configurations before continuous parameters are sampled.

Scenes are organized into three complexity levels, illustrated in Figure~\ref{fig:complexity}. Simple scenes contain four rooms, approximately $64\,\mathrm{m}^2$, one source, 8 to 15 objects, and 3 to 5 doors. Medium scenes contain six rooms, approximately $120\,\mathrm{m}^2$, two sources, 15 to 30 objects, and 5 to 8 doors. Complex scenes contain nine rooms, approximately $215\,\mathrm{m}^2$, three sources, 25 to 50 objects, and 8 to 12 doors. Within each level, room dimensions, aspect ratios, adjacency relations, door positions, object placements, source locations, source powers, and material assignments are sampled subject to the structural constraints.

The radio field is generated from source power at a reference distance of 1 m, distance dependent attenuation, and accumulated attenuation from intersected structures. Source powers are sampled from $[-35,-25]$ dBm, path loss exponents from $[2.0,4.2]$, and measurement noise standard deviations from $[1,4]$ dB. The resulting field is clipped to $[-100,-20]$ dBm. For multiple sources, received powers are combined in the linear domain and then converted to dBm. Each generated scene stores the dense field, semantic scene graph, simulator parameters, and deterministic question programs required for reproducible evaluation.

\subsubsection{Question \& Answer Generation and Data Separation: }

The dataset contains 450 human authored semantic templates distributed across the seven reasoning categories described in the main paper. Each template is linked to a deterministic program that evaluates the relevant scene graph and field quantities. Five paraphrases vary the language while preserving the same semantic program. The data split is performed at the semantic program family level. The 225 training templates and 225 test templates are disjoint, and all paraphrases of a template remain in the same split. Training, validation, and test floorplans are generated from separate random seeds. Test scenes additionally contain unseen edit combinations and physical parameter ranges. The demonstration scene used in the prompt is excluded from every split.

The final dataset contains 4,000 training scenes, 400 validation scenes, and 1,500 test scenes. Each training scene contributes 225 questions from the training families. Each test scene is evaluated using 225 test questions, with one paraphrase sampled for each semantic program. The validation scenes are used for architecture selection, stopping criteria, and checkpoint selection. All settings are frozen before test evaluation.

\subsection{Incremental Scene Graph Construction}
\label{sec:scenegraphdetails}

The scene graph is constructed incrementally to handle partial observability. In simulation, only entities within the current sensor range and field of view are exposed. In real world experiments, the pipeline utilizes RTAB-Map for camera pose estimation and metric mapping, SAM~3 for semantic mask extraction, and ConceptGraphs for multi-view association.

Mask observations are projected into the 3D world frame using depth and camera pose data. An observation is matched to an existing node if their intersection-over-union (IoU) exceeds 0.25 and their centroids are within 0.75\,m. If multiple candidates meet these criteria, the best match is selected by equally weighting geometric overlap and semantic similarity. Unmatched observations initialize provisional nodes. To ensure robustness, a node only becomes persistent after receiving at least three observations from two distinct camera poses, at which point its geometry and semantic labels are continually updated via confidence-weighted averaging. Graph edges represent physical and semantic relationships. Room nodes are generated from connected free space delineated by structural boundaries, with door openings establishing connectivity between them. Additionally, object containment is determined by footprint overlap, room adjacency by shared structural boundaries, and object proximity by a support distance of less than 1\,m.

To maintain a valid region-level action space under partial observability, the currently observed free space is partitioned into provisional spatial regions from the initial frame. Each region is assigned a stable geometric identifier and support polygon, allowing the policy to issue region-level actions even before complete room boundaries or semantic labels are available. As exploration expands the occupancy map, these regions are incrementally refined, merged, or extended according to newly observed structural boundaries and door openings. Once sufficient evidence is available, provisional regions are associated with persistent room nodes based on spatial overlap, while updated region identifiers are supplied to the policy at the next interaction step. Thus, the scene graph always contains actionable spatial regions without exposing unobserved semantic information.

\subsection{Intervention Vocabulary}
\label{sec:fullinterventions}

FLaME-Sim instantiates each intervention using a fixed typed vocabulary,
summarized in Table~\ref{tab:interventions}. Identity parameters reference
entities in the factual scene graph, positions are represented using normalized
coordinates and a target room, and material parameters use the simulator
material vocabulary. During training, parameter losses are applied only to the
parameters defined for the corresponding intervention class.

\begin{figure*}[t]
    \centering
    \setlength{\fboxsep}{5pt}
    \setlength{\fboxrule}{0.6pt}

    \noindent
    \fcolorbox{questionblue}{blue!3}{%
        \begin{minipage}[t]{0.465\textwidth}
            \textbf{\textcolor{questionblue}{Question Template}}
            \vspace{2pt}

            \small
            \emph{If we reposition the access point from
            \qslot{ap\_room} to the geometric centroid of the floorplan
            and remove the metal shelving unit in \qslot{obj\_room}, what
            happens to the global coverage minimum?}
        \end{minipage}
    }%
    \hfill
    \fcolorbox{answerorange}{orange!4}{%
        \begin{minipage}[t]{0.465\textwidth}
            \textbf{\textcolor{answerorange}{Answer Template}}
            \vspace{2pt}

            \small
            \emph{Moving the access point to the floorplan centroid and
            removing the metal shelving unit raises the global minimum from
            \aslot{old\_min} to \aslot{new\_min} dBm, an improvement of
            \aslot{change} dB.}
        \end{minipage}
    }

    \vspace{5pt}

    \noindent
    \fcolorbox{algorithmviolet}{violet!3}{%
        \begin{minipage}[t]{0.465\textwidth}
            \textbf{\textcolor{algorithmviolet}{Deterministic Algorithm}}
            \vspace{2pt}

            \small
            \begin{enumerate}[
                leftmargin=1.35em,
                itemsep=1pt,
                topsep=1pt
            ]
                \item Select the active access point in \texttt{Room1}.
                \item Compute the centroid of the traversable floor area.
                \item Move the access point and remove the metal shelving
                unit in \texttt{Room3}.
                \item Rerender the complete counterfactual field.
                \item Compute factual and edited minimum, and signed change.
                \item Insert the computed values into the answer template.
            \end{enumerate}
        \end{minipage}
    }%
    \hfill
    \fcolorbox{resultgreen}{green!3}{%
        \begin{minipage}[t]{0.465\textwidth}
            \textbf{\textcolor{resultgreen}{Generated Question and Answer}}
            \vspace{2pt}

            \small
            \textbf{Question:}
            If we reposition the access point from Room1 to the geometric
            centroid of the floorplan and remove the metal shelving unit in
            Room3, what happens to the global coverage minimum?

            \vspace{3pt}

            \textbf{Answer:}
            Moving the access point to the floorplan centroid and removing
            the metal shelving unit in Room3 raises the global minimum from
            \resultvalue{$-78.9$} to approximately
            \resultvalue{$-60.1$} dBm, an improvement of
            \resultvalue{$18.8$} dB.
        \end{minipage}
    }

    \caption{Deterministic question and answer generation in FLaME-Sim.
    Scene-valid values are inserted into the question template, the
    associated semantic program applies the structured interventions and
    evaluates the rerendered field, and the computed values are inserted
    into the answer template, following the generation procedure and the counterfactual model.}
    \label{fig:deterministic_qa}
\end{figure*}

\begin{figure*}[t]
    \centering
    \setlength{\fboxsep}{5pt}
    \setlength{\fboxrule}{0.6pt}

    \fcolorbox{questionblue}{blue!3}{%
        \begin{minipage}{0.955\textwidth}
            \textbf{\textcolor{questionblue}{System Prompt and Action Grammar}}
            \vspace{2pt}

            \small
            You are an embodied spatial process reasoning agent. Use only
            \texttt{QUESTION}, \texttt{ROBOT\_STATE},
            \texttt{VALID\_REGIONS}, \texttt{SCENE\_GRAPH\_JSON},
            \texttt{FACTUAL\_MEMORY}, and, when supplied,
            \texttt{COUNTERFACTUAL\_MEMORY}. The posterior mean estimates the
            spatial process, while posterior variance represents epistemic
            uncertainty from sparse observations. The scene graph and memories
            may be incomplete.

            \vspace{3pt}

            \textbf{Navigate:} Select one identifier from
            \texttt{VALID\_REGIONS} only when additional evidence may change
            the answer. A deterministic planner computes a collision free path,
            collects process measurements and RGB D observations, and updates
            the scene graph and field belief. Do not invent regions,
            coordinates, or paths.

            \vspace{2pt}

            \noindent
            \texttt{\{"action":"navigate","region\_id":"<valid region>"\}}

            \vspace{3pt}

            \textbf{Answer:} Return the final grounded response and terminate
            the interaction.

            \vspace{2pt}

            \noindent
            \texttt{\{"action":"answer","answer":"<grounded response>"\}}

            \vspace{3pt}

            Do not invent rooms, objects, sources, measurements, field values,
            spatial relations, or intervention effects. Respect the candidate
            set specified in the question. Numerical answers must include units
            and only supported precision. Navigate only when unresolved evidence
            may alter the conclusion. For counterfactual questions, compare
            \texttt{COUNTERFACTUAL\_MEMORY} with
            \texttt{FACTUAL\_MEMORY} and describe the change as predicted rather
            than physically observed. Return exactly one valid JSON action and
            no additional text.
        \end{minipage}
    }

    \vspace{-3pt}
    \caption{System prompt and constrained action grammar provided to
    \FLaME and all baseline language models.}
    \label{fig:system_prompt}
    \vspace{-5pt}
\end{figure*}

\subsection{Radio Propagation Physics Model \& Rendering}
\label{sec:propagation}

For source $s$ with reference power $P_s$ at distance $d_0=1$ m, the uncombined received power at location $x$ is
\begin{align}
P_s(x)={}&P_s-10n_s\log_{10}\left(
\frac{\max(\|x-x_s\|_2,d_0)}{d_0}\right) \\
&-\sum_{b\in\mathcal{B}(x_s,x)}A_b.
\end{align}
where $n_s$ is the path loss exponent and $\mathcal{B}(x_s,x)$ is the set of structural and object supports intersected by the line segment from the source to $x$. Each intersection contributes material attenuation $A_b$. Multiple sources are combined by converting each dBm value to linear power,
\begin{align}
P(x)&=10\log_{10}\left(\sum_s 10^{P_s(x)/10}\right)+\epsilon(x),\\
\epsilon(x)&\sim\mathcal{N}(0,\sigma_{\mathrm{meas}}^2).
\end{align}
The dense field is evaluated at 0.1 m spacing before rasterization. The simulator stores the unclipped field for exact program evaluation and a clipped version in $[-100,-20]$ dBm for model input. Door state changes only the attenuation assigned to the door segment. Source and structural interventions therefore share the same renderer, which ensures that factual and counterfactual targets differ only by the specified edit.

We consider eight materials (each object and wall in the scene is generated and allocated a material for diversity, including drywall with an attenuation of 3 dB per crossing, brick at 8 dB, tile at 5 dB, wood at 4 dB, glass at 2 dB, metal at 10 dB, plastic at 2 dB, and fabric at 1 dB), which is a necessary step because the scene graphs collected by the robots do not inherently contain material information that accounts for realistic physical properties. We essentially exclude the material information in the scene graph given in data plane.

\subsection{Deterministic Question and Answer Generation}
\label{sec:qaprograms}

FLaME-Sim generates each ground truth Q\&A from a human written template paired with a deterministic program as shown in Fig. \ref{fig:deterministic_qa}. Typed slots for rooms, objects, sources, thresholds, physical parameters, and interventions are filled only with entities that satisfy the required scene constraints. The program then operates on the ground truth scene graph and spatial field to compute the requested room statistic, field property, uncertainty measure, physical parameter, or intervention effect. Table~\ref{tab:qaprograms} summarizes, for each of the seven reasoning categories, the required evidence, the deterministic operation, and the resulting target answer. Its output is stored as a structured target and inserted into a verified answer template. The five textual configurations vary only the wording and preserve the same underlying computation.

For counterfactual questions, the simulator copies the factual scene, applies the specified interventions, rerenders the field, and compares the factual and edited states using full precision values. Combined edits are applied sequentially, and rounding is used only in the final natural language answer. If a requested physical condition is outside the valid parameter range, the answer explicitly reports that it is infeasible. The factual and counterfactual fields are retained for model training, while each question record stores only the values required for reasoning and evaluation.

\begin{table}[ht]
\centering
\caption{Deterministic grading tolerances used before free form judging.}
\label{tab:tolerances}
\small
\begin{tabularx}{\linewidth}{@{}lX@{}}
\toprule
Target type & Correctness rule \\
\midrule
Room or entity & exact normalized identity \\
Coordinate & Euclidean error at most 0.75 m \\
RSSI value & absolute error at most 3 dB \\
Area fraction & absolute error at most 5 percentage points \\
Relative change & correct sign and relative error at most 10 percent \\
Ranked rooms & correct top choice and pairwise order \\
Affected region set & intersection over union at least 0.7 \\
Feasibility & correct feasible or infeasible decision \\
\bottomrule
\end{tabularx}
\end{table}

\begin{table}[ht]
\centering
\caption{Free form judge rubric.}
\label{tab:rubric}
\small
\begin{tabularx}{\linewidth}{@{}cX@{}}
\toprule
Score & Interpretation \\
\midrule
10 & correct conclusion, quantities, units, entities, constraints, and explanation \\
8 & correct conclusion with a minor omission that does not change the answer \\
6 & partially correct evidence or quantity, but the main conclusion remains usable \\
4 & mixed answer with one central error or unsupported conclusion \\
2 & weak relation to the target with substantial factual errors \\
0 & incorrect, contradictory, invalid, or no answer \\
\bottomrule
\end{tabularx}
\end{table}

\begin{table*}[t]
\centering
\caption{Question categories and deterministic construction of their target answers.}
\label{tab:qaprograms}

\small
\setlength{\tabcolsep}{3.5pt}
\renewcommand{\arraystretch}{1.08}

\begin{tabular}{
@{}
>{\raggedright\arraybackslash}p{0.12\textwidth}
>{\raggedright\arraybackslash}p{0.25\textwidth}
>{\raggedright\arraybackslash}p{0.31\textwidth}
>{\raggedright\arraybackslash}p{0.25\textwidth}
@{}
}
\toprule
\textbf{Category}
&
\textbf{Required Evidence}
&
\textbf{Deterministic Operation}
&
\textbf{Target Answer}
\\
\midrule

\textbf{Descriptive}
&
Source hypotheses, room supports, and field extrema
&
Associate each detected source or field extremum with its corresponding semantic region
&
Room or entity identity, optionally with its estimated location
\\

\textbf{Spatial}
&
Field gradients, entity positions, room geometry, and structural boundaries
&
Evaluate relative direction, distance, containment, proximity, or the location of the maximum field gradient
&
Spatial relation, ordered comparison, or identified boundary region
\\

\textbf{Quantitative}
&
Posterior mean or target field together with the valid spatial mask
&
Compute a field value, regional average, thresholded area, ratio, percentage, or signed difference
&
Scalar value with the appropriate unit and numerical tolerance
\\

\textbf{Uncertainty}
&
Posterior variance, regional coverage, and measurement density
&
Aggregate epistemic uncertainty within each candidate region and compare evidence sufficiency
&
Ranked region together with a sufficient or insufficient evidence label
\\

\textbf{Explanatory}
&
Source distance, crossed structures, material attenuation, and local field variation
&
Decompose the predicted field change into distance based and structure based contributions
&
Ranked causal factors with their estimated contributions
\\

\textbf{Physics}
&
Propagation parameters, environmental configuration, and the requested physical constraint
&
Solve a bounded continuous or discrete feasibility problem using the propagation model
&
Feasible parameter value, required configuration, or an explicit infeasibility statement
\\

\textbf{Counterfactual}
&
Factual field, predicted edited field, affected regions, and structured intervention
&
Compare factual and intervened regional statistics, extrema, coverage, and spatial field changes
&
Signed change, affected regions, and a grounded explanation of the intervention effect
\\

\bottomrule
\end{tabular}
\end{table*}

\subsection{Prompt and Memory Serialization}
\label{sec:promptdetails}

The prompt, shared by FLaME and all baselines, specifies the agent role, field semantics, action grammar, and answer requirements as shown in Fig. \ref{fig:system_prompt}. At each step, the model receives the question, robot state, remaining budget, valid region identifiers, the scene graph serialized as JSON, and the current spatial belief. For FLaME, each memory token is accompanied by an ordered descriptor containing its type, support, parent region, centroid, extent, and regional posterior statistics. Counterfactual memory is provided only for intervention questions. Numerical values in text are rounded to two decimal places, while the projected tokens retain their full representations. The model selects either a valid sensing region or a final answer; navigation and measurement collection are executed by the deterministic low level planner. A factual token descriptor has the following text form:
\begin{lstlisting}[style=promptstyle]
[token=37 type=room parent=0 label=Room_3 center=(6.42,4.18)
extent=(3.10,2.85) mean=-58.73 std=4.20 min=-69.11 max=-49.82
uncertainty_mean=1.84 uncertainty_max=3.92]
\end{lstlisting}
Counterfactual tokens use the same form and add the state label \texttt{edited}. The model does not receive the ground truth field or the deterministic answer program.

\subsection{Judge Rubric and Answer Normalization}
\label{sec:judge}

Before judge evaluation, method names are removed, room aliases are normalized, numeric strings are parsed, and common unit variants are mapped to one representation. The deterministic checks in \cref{tab:tolerances} are stored with each episode. The judge receives the question, deterministic reference, normalized candidate answer, and the scoring rubric of Table~\ref{tab:rubric}. It does not receive the method identity, trajectory, or score from any deterministic check. For numerical questions, a response cannot receive more than 6 when it violates the deterministic tolerance. For recommendation questions, a response cannot receive more than 4 when it recommends an entity outside the candidate set. For counterfactual questions, a response cannot receive more than 4 when the direction of change is incorrect. These caps prevent fluent explanations from masking objective errors.

\subsection{Real World's Physical System Configuration}
\label{sec:physicalconfig}

\begin{table}[ht]
\centering
\caption{Physical sensing and navigation configuration.}
\label{tab:physicalconfig}
\small
\begin{tabularx}{\linewidth}{@{}lX@{}}
\toprule
Item & Configuration \\
\midrule
Robot & TurtleBot2e \\
Map resolution & 0.05 m \\
Maximum translation & 0.22 m per second \\
Maximum rotation & 0.8 radians per second \\
RGB D stream & $640\times480$ at 30 Hz \\
Semantic graph update & 1 Hz \\
RSSI sampling & 2 Hz \\
Obstacle clearance & 0.30 m \\
Goal tolerance & 0.35 m \\
Dense reference spacing & approximately 0.25 m \\
\bottomrule
\end{tabularx}
\end{table}

The TurtleBot2e operates at a maximum translational speed of 0.22 m per second and a maximum rotational speed of 0.8 radians per second as summarized in Table~\ref{tab:physicalconfig}. The occupancy map uses 0.05 m cells. RGB D frames are captured at $640\times480$ resolution and 30 Hz, while semantic graph updates run at 1 Hz. RSSI is queried at 2 Hz and timestamped in the same robot clock as camera poses. Measurements are transformed to the world frame using the interpolated robot pose at the RSSI timestamp. Similar to the simulations, a navigation action selects a region, not a fixed point. The planner samples collision free candidate points inside the support, rejects points within 0.30 m of an obstacle, and selects the reachable point with the largest posterior variance. A star search computes a grid path, which is smoothed before execution. New RSSI and RGB D observations are retained along the complete route. An action ends when the robot enters a 0.35 m tolerance around the target point or when the planner reports failure.

WiFi sources use fixed channels during each field collection. The receiver orientation and robot sensor height are held constant. Dense reference trajectories use approximately 0.25 m spatial spacing and are repeated when packet loss produces a gap larger than 0.5 m. The value assigned to a reference cell is the median of all measurements within 0.2 m, which suppresses short transient fluctuations without removing stable spatial variation.

\clearpage

\section{Experimental Setup Details}
\label{sec:experimentalsetup}

\subsection{The Three Training Phases of FlaME}
\label{sec:training}

FLaME is trained in three stages, summarized in Table \ref{tab:trainingconfig}. First, the scene encoder, field encoder, cross modal memory, and field decoder are pretrained using factual GP posterior states. Four sampling densities are generated for each of the 4,000 training scenes, resulting in 16,000 factual states. Second, the intervention encoder and transition network are trained on 96,000 factual and counterfactual pairs, obtained by sampling five nonnull interventions and one null intervention for each state. Third, the memory module, adapter, action head, stopping head, and language model adapters are jointly optimized using embodied question episodes. The language model training set contains 900,000 episodes before filtering. During each epoch, one paraphrase is sampled for every semantic template, and category balanced sampling prevents overrepresentation of descriptive questions. Each episode contains intermediate navigation targets followed by a verified terminal answer. Episodes for which the deterministic answer program cannot be evaluated are removed before training. Optimization settings and checkpoint criteria are provided in Table \ref{tab:trainingconfig}.

\subsection{Computational Requirements and Environment}
\label{sec:compute}

All experiments were conducted on one institutional node with two NVIDIA A100 GPUs; Table~\ref{tab:software} lists the full compute environment and approximate runtime. The Llama 70B backbone used four bit quantization, activation checkpointing, and parameter sharding. Scene generation used parallel CPU workers, while closed loop evaluation used batch size one because each action updates the subsequent trajectory.

\begin{table}[ht]
\centering
\caption{Compute environment and approximate runtime.}
\label{tab:software}
\small
\begin{tabularx}{\linewidth}{@{}lXX@{}}
\toprule
Item & Ours & Minimum \\
\midrule
GPU & $2\times$ A100, 80 GB & $2\times$ 48 GB for training; 1$\times$80 GB for evaluation \\
CPU memory & 256 GB & 128 GB \\
Storage & 2 TB SSD & 500 GB SSD \\
Software & PyTorch 2, CUDA 12, Linux & PyTorch 2, CUDA 11.8 or later, Linux \\
Distributed setup & Parameter sharding over two GPUs & Required for Llama 70B adaptation \\
Memory training & $\sim$18 h & $\sim$30 h \\
Counterfactual training & $\sim$26 h & $\sim$40 h \\
Qwen adaptation & $\sim$14 h & $\sim$24 h \\
Llama adaptation & $\sim$42 h & $\sim$72 h \\
Evaluation & Batch size 1, five seeds & Batch size 1 \\
\bottomrule
\end{tabularx}

\vspace{2pt}
\parbox{\linewidth}{\footnotesize
\textit{Note:} Runtime values are approximate and depend on GPU type, memory bandwidth, implementation, and distributed configuration. The minimum configuration assumes four bit backbone weights, activation checkpointing, and parameter efficient adaptation.}
\end{table}

\begin{table*}[t] \centering \caption{Training configuration for the three stages of \FLaME.} \label{tab:trainingconfig} \small \begin{tabularx}{\textwidth}{@{}lXXX@{}} \toprule Configuration & Memory training & Counterfactual training & Language model training \\ \midrule Training items & 16,000 factual states & 96,000 intervention pairs & 900,000 episodes \\ Optimizer & AdamW & AdamW & AdamW \\ Learning rate & $2\times10^{-4}$ & $2\times10^{-4}$ & $1\times10^{-4}$ \\ Warmup & 5 percent & 5 percent & 3 percent \\ Epochs & 40 & 30 & 3 \\ Effective batch size & 64 & 64 & 128 \\ Precision & bfloat16 & bfloat16 & four bit base weights with bfloat16 adapters \\ Checkpoint criterion & reconstruction loss & counterfactual field RMSE & overall validation score \\ \bottomrule \end{tabularx} \end{table*}

\subsection{Baselines and Fairness Controls}
\label{sec:baselines}

The flattened posterior baseline serializes the mean and variance rasters as a one dimensional numerical sequence. The patch token baseline divides the same raster into uniform regions and projects each region to a position augmented token. Fine tuned baselines use the same question episodes, answer supervision, sensing objective, prompt instruction, demonstrations, scene graph, initial observations, action parser, planner, interaction budget, and evaluation protocol as \FLaME. They exclude hierarchical supports and counterfactual memory.

The comparison therefore holds the language backbone and embodied interface fixed. The PT baseline uses 54 tokens. An equal budget PT analysis increases the uniform representation to 118 tokens and does not improve performance, as reported in the main paper. Proprietary models receive flattened posterior values because their interfaces do not support learned memory projection. Fixed evidence comparisons disable all navigation. The sensing comparison uses the same low level planner for both policies and differs only in whether region choice is guided by the question or by global uncertainty.

The deterministic programs used to generate and grade
questions operate on privileged simulator state and dense
ground-truth fields. These programs, their intermediate
variables, and the underlying simulator parameters are not
provided to FLaME or any baseline. At evaluation time, all
methods receive only the partially observed scene graph,
Gaussian Process belief, robot state, question, valid region
set, and the common prompt components described above.
Ground-truth question metadata is used only to construct
training targets and evaluation references; it is not available
to the policy during testing.

\subsection{Evaluation Metrics}
\label{sec:metrics}

A blinded GPT 4 judge at temperature zero scores free form responses from 0 to 10 against the deterministic answer and a fixed rubric. The score is multiplied by 10. The overall score measures whether the conclusion and supporting evidence agree with the reference. The numerical score evaluates questions that require values, thresholds, comparisons, or locations. Numerical programs apply category specific tolerances before judge evaluation. 

We distinguish three quantities for analysising hierarchical and counterfactual memory throughout the evaluation: First, memory reconstruction RMSE measures the error between the field decoded from the spatial memory and the Gaussian Process posterior evaluated on the $512 \times 512$ grid. It therefore measures information preserved by the memory representation rather than error with respect to the underlying physical field.  Second, field estimation RMSE compares the Gaussian Process estimate with the simulator or physically measured ground-truth field.  Third, counterfactual prediction RMSE compares the field predicted after an intervention with the corresponding rerendered or physically measured counterfactual field. Unless explicitly stated otherwise, RMSE values reported in the memory ablations refer to memory reconstruction RMSE. The three scores of reasoning (overall, embodied and numerical) are represented with percentage points.

\subsubsection{Embodied Reasoning Efficiency Metric: }

Standard Success weighted by Path Length (SPL) jointly evaluates navigation success and efficiency by weighting successful episodes according to the ratio between the shortest feasible path and the
executed path length~\cite{anderson2018evaluation}. Our setting differs from conventional navigation because task performance is represented by
a continuous answer-quality score, and the minimum number of sensing
interactions required to answer a question is generally unknown.
Therefore, we introduce an SPL-inspired embodied score that discounts
answer quality according to the interaction cost. For episode $i$, the embodied score is as follows: 
\begin{equation}
E_i=\frac{A_i}{1+0.5l_i/10},
\label{eq:embodied}
\end{equation}
where $A_i$ is the final answer score and $l_i$ is the number of
high-level interaction steps. The maximum interaction budget is fixed at $10$. The coefficient $0.5$ bounds the efficiency penalty: an answer produced without additional interaction retains its full score, whereas an agent using the complete interaction budget retains two-thirds of its answer score rather than being assigned zero. The aggregate embodied score is computed by averaging $E_i$ across all evaluation episodes. This metric rewards agents that obtain accurate answers with fewer sensing interactions while avoiding the excessive penalty imposed by a
linear factor that becomes zero at the interaction limit. Because a combined score may obscure the source of performance differences, we also report the raw answer score, number of measurements, travel distance, and number of high-level interactions separately.

The judge validation set contains 1,100 answers from 10 environments. Method names are removed and answers are randomly ordered. One independent human annotator evaluated the 1{,}100 blinded answers, obtaining Spearman correlations of 0.81 with the judge. Deterministic checks are applied before language evaluation for room identity, entity identity, threshold direction, signed counterfactual change, and numerical tolerance. The independent unit for uncertainty estimates is the scene rather than the question. Questions from one scene share geometry and field structure. Reported values are means and standard deviations over five independent evaluation trials with identical scenario sets and different sensing and generation seeds.

\subsection{Spatial Field Representations and Encoders}
\label{sec:resolution}

Our pipeline explicitly distinguishes between an evaluation resolution and an encoder resolution. The Gaussian Process posterior is evaluated on a $512\times512$ grid, which serves as the strict baseline for all reported field RMSE and deterministic reasoning tasks. For computational efficiency, the input is downsampled via area-average pooling to a $128\times128$ encoder resolution and compressed into memory tokens, with the decoded output bilinearly upsampled back to $512\times512$ for final error evaluation. As detailed in Table~\ref{tab:capacity}, expanding the encoder capacity offers diminishing returns: encoding directly at $512\times512$ provides a marginal 0.04~dB RMSE improvement at sixteen times the computational cost, while increasing the uniform patch budget yields negligible reasoning gains. Furthermore, raising the FLaME token cap beyond the default of 160 barely increases the realized token count, demonstrating that memory requirements are naturally bounded by scene geometry rather than artificial budget constraints. Unless otherwise stated, RMSE reported in all the Tables measures the decoded memory field against the corresponding GP posterior evaluated on the 512$\times$512 grid; it evaluates memory compression rather than GP estimation error against the underlying ground-truth field.

\begin{table}[t]
\centering
\caption{Representation capacity. Token budget is reported as the maximum permitted followed by the average realized count, since the priority rule caps rather than fixes memory size. Encoder input is the decimated raster; the evaluation grid is $512\times512$ throughout. RMSE is measured between the decoded memory and the GP posterior, not between the GP posterior and the simulator ground truth.}
\label{tab:capacity}
\small
\begin{tabularx}{\linewidth}{@{}Xcccc@{}}
\toprule
Setting & Max & Realized & RMSE (dB) & Overall \\
\midrule
Patch tokens & 54 & 54 & $2.10$ & $55.3\pm2.5$ \\
Patch tokens & 118 & 118 & $2.04$ & $55.6\pm2.4$ \\
Patch tokens & 236 & 236 & $1.98$ & $54.9\pm2.7$ \\
\midrule
\FLaME & 40 & 39 & $1.83$ & $68.4\pm2.1$ \\
\FLaME & 80 & 76 & $1.54$ & $73.1\pm1.6$ \\
\FLaME (default) & 160 & 118 & $1.41$ & $75.7\pm1.3$ \\
\FLaME & 236 & 121 & $1.39$ & $75.9\pm1.4$ \\
\midrule
\multicolumn{5}{@{}l}{\textit{Encoder input resolution, budget fixed at 160/118 tokens}} \\
\quad $64\times64$ & 160 & 118 & $1.68$ & $73.1\pm1.7$ \\
\quad $128\times128$ (default) & 160 & 118 & $1.41$ & $75.7\pm1.3$ \\
\quad $256\times256$ & 160 & 118 & $1.38$ & $75.9\pm1.4$ \\
\quad $512\times512$& 160 & 118 & $1.37$ & $75.8\pm1.5$ \\
\bottomrule
\end{tabularx}
\end{table}

\section{Ablation Studies}
\label{sec:ablations}

Every ablation retrains the affected components from scratch based on their same training objectives mentioned in the main paper and previous subsections. We made sure no ablation reuses a checkpoint from the full model. Unless a variant modifies the backbone, all rows use Llama 70B with the adaptation configuration of Section~\ref{sec:llmgrounding} and share the prompt, demonstrations, scene graph serialization, action grammar, parser, planner, budget $L=10$, and evaluation protocol. Each variant is evaluated on the same 1,500 held-out test scenes across five independent trials. Table~\ref{tab:oodranges} states the ranges defining the out of distribution condition.

\begin{table}[t]
\centering
\caption{Generation ranges by split. Test scenes extend beyond the training support on every continuous parameter and hold out 14 intervention compositions.}
\label{tab:oodranges}
\small
\begin{tabularx}{\linewidth}{@{}Xccc@{}}
\toprule
Parameter & Train & Validation & Test \\
\midrule
Source power (dBm) & $[-33,-27]$ & $[-33,-27]$ & $[-35,-25]$ \\
Path loss exponent & $[2.2,3.8]$ & $[2.2,3.8]$ & $[2.0,4.2]$ \\
Noise std.\ (dB) & $[1.0,3.0]$ & $[1.0,3.0]$ & $[1.0,4.0]$ \\
Objects per scene & $[8,40]$ & $[8,40]$ & $[8,50]$ \\
Material classes & 6 of 8 & 6 of 8 & all 8 \\
Power multiplier & $[0.5,2.0]$ & $[0.5,2.0]$ & $[0.25,3.0]$ \\
Floorplan seeds & $0$--$3999$ & $4000$--$4399$ & $5000$--$6499$ \\
\bottomrule
\end{tabularx}
\end{table}

\subsection{Hierarchical Spatial Memory}
\label{sec:ablationmemory}

The central question is whether the gain comes from learned scene and field fusion, from hierarchical organization, or from token count. The flat learned variant retains both encoders, the cross-modal fusion, the typed descriptors, the reconstruction objective, and the alignment objective, but replaces the six hierarchical support types with 118 uniform supports and omits the hierarchy-consistency objective, which is undefined without parent-child structure. It therefore isolates hierarchical organization at a matched budget. 

\begin{table*}[t]
\centering
\caption{Hierarchical memory ablation at a matched budget of 118 tokens. The flat learned variant retains both encoders, fusion, typed descriptors, and the reconstruction and alignment objectives, so its difference from the full model isolates hierarchical supports together with parent-child consistency. The flat learned variant isolates hierarchical supports and the hierarchy-consistency objective jointly; it does not isolate either component individually. The two measures need not be monotonic: RMSE evaluates how accurately the decoder reconstructs the GP posterior, whereas the reasoning score additionally depends on whether the LLM can identify and address the correct semantic region.}
\label{tab:ablationmemory}
\small
\resizebox{\textwidth}{!}{%
\begin{tabular}{@{}lccccccc@{}}
\toprule
Variant & RMSE (dB) & Overall & Spatial & Quantitative & Uncertainty & Explanatory & Counterfactual \\
\midrule
\FLaME, full hierarchical memory & $1.41\pm0.06$ & $75.7\pm1.3$ & $85.3\pm0.9$ & $80.2\pm1.3$ & $78.5\pm1.7$ & $67.4\pm2.0$ & $74.2\pm2.5$ \\
$-$ learned descriptor embedding & $1.63\pm0.08$ & $73.4\pm1.5$ & $82.1\pm1.6$ & $77.0\pm1.8$ & $74.6\pm2.0$ & $64.3\pm2.3$ & $70.8\pm2.8$ \\
$-$ textual descriptor to the LLM & $1.41\pm0.06$ & $71.2\pm1.7$ & $80.4\pm1.8$ & $74.9\pm2.0$ & $72.8\pm2.2$ & $63.0\pm2.5$ & $69.4\pm2.9$ \\
$-$ both descriptors (unordered memory) & $1.89\pm0.09$ & $69.3\pm1.8$ & $78.6\pm1.9$ & $73.1\pm2.1$ & $71.4\pm2.4$ & $61.8\pm2.7$ & $66.5\pm3.1$ \\
$-$ hierarchy (flat learned supports) & $1.72\pm0.08$ & $66.4\pm2.0$ & $74.9\pm2.2$ & $71.8\pm2.4$ & $68.2\pm2.6$ & $59.3\pm2.9$ & $61.9\pm3.3$ \\
$-$ scene encoder (field supports only) & $1.66\pm0.07$ & $61.7\pm2.2$ & $68.4\pm2.5$ & $70.9\pm2.3$ & $67.8\pm2.5$ & $48.6\pm3.2$ & $55.4\pm3.5$ \\
$-$ field encoder (scene supports only) & $4.83\pm0.31$ & $52.4\pm2.6$ & $71.2\pm2.4$ & $41.3\pm3.4$ & $38.9\pm3.7$ & $50.1\pm3.0$ & $44.7\pm3.8$ \\
Uniform learned token memory (54 tok) & $2.10\pm0.11$ & $58.6\pm2.4$ & $69.4\pm2.7$ & $62.7\pm2.9$ & $63.0\pm3.0$ & $53.9\pm3.1$ & $47.8\pm3.9$ \\
FT Llama 70B + PT (54 tok, no fusion) & {--} & $55.3\pm2.5$ & $67.2\pm2.7$ & $58.4\pm3.1$ & $60.4\pm2.6$ & $51.7\pm3.1$ & $28.3\pm3.4$ \\
\bottomrule
\end{tabular}}
\end{table*}

\begin{figure}[t]
\centering
\includegraphics[width=\columnwidth]{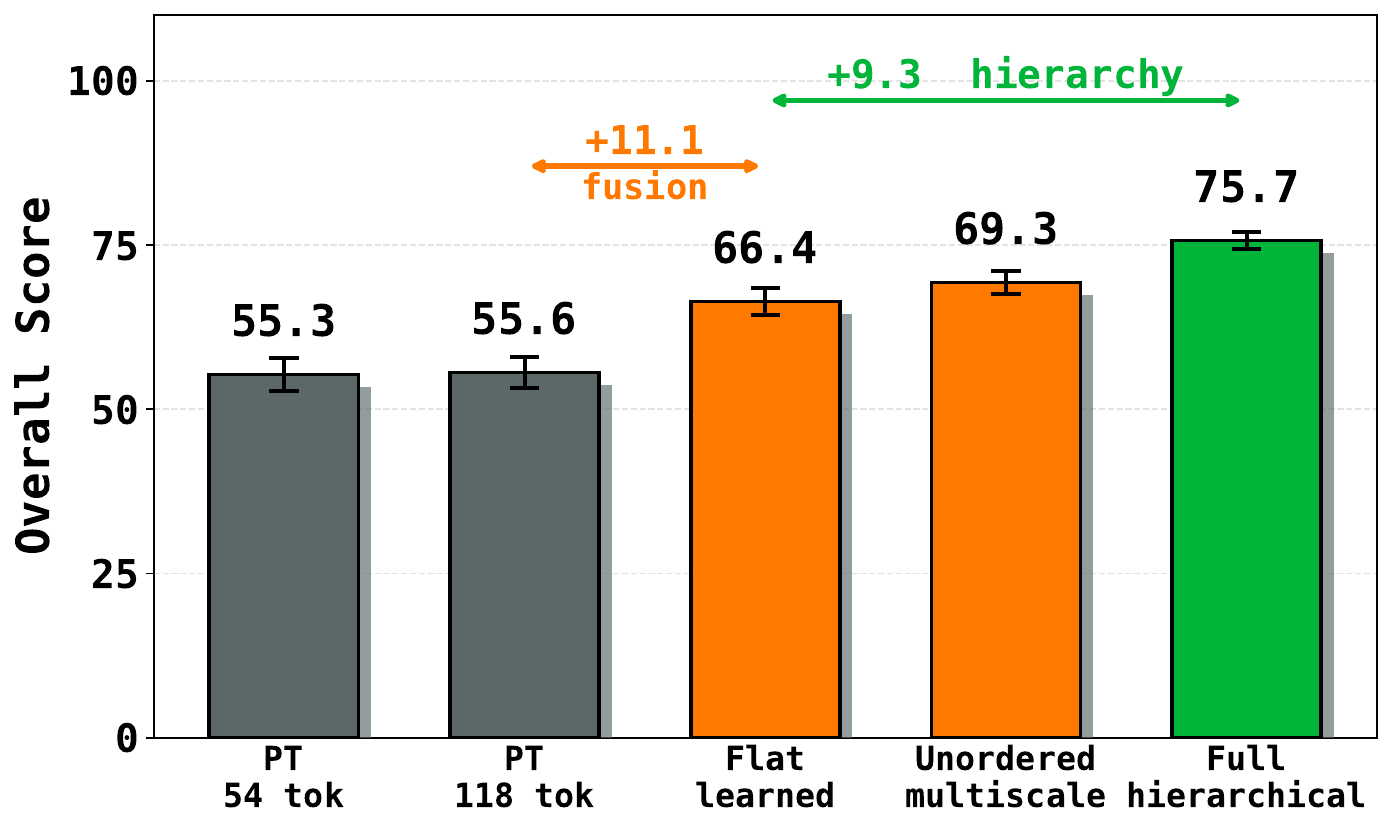}
\caption{Decomposition of the matched Llama 70B improvement at a fixed 118-token budget. Of the 20.4-point difference over fine tuned (FT) Llama 70B + PT, 11.1 points arise from learned scene-field fusion and 9.3 additional points arise from hierarchical supports with parent-child consistency.}
\label{fig:decomposition}
\end{figure}

For the matched Llama 70B comparison, the 20.4-point difference between FLaME and FT Llama 70B + PT decomposes into two comparable contributions, shown in Figure~\ref{fig:decomposition}. Learned dual encoder fusion at a flat organization recovers 11.1 points, from 55.3 to 66.4. Replacing that flat organization with hierarchical supports and parent-child consistency recovers a further 9.3 points, to 75.7. Typed descriptors are present in both configurations and cannot be credited to the second step; their contribution is measured separately in the three descriptor rows. Because the budget is fixed at 118 across both steps, neither contribution can be attributed to context length. The gain should therefore not be described as arising from hierarchical grounding alone. Thus, the matched-backbone improvement should be attributed jointly to learned scene-field fusion and hierarchical organization, rather than to hierarchy alone. At a fixed Llama-70B backbone and a matched budget of
118 memory tokens, FLaME improves the overall score from
$55.3$ to $75.7$, a difference of $20.4$ points. Learned
scene--field fusion with a flat token organization accounts for $11.1$ points, increasing performance from $55.3$ to $66.4$. Replacing the flat organization with hierarchical supports and parent--child consistency contributes an additional $9.3$ points, increasing performance from $66.4$ to $75.7$. The improvement should therefore be attributed jointly to learned scene--field fusion and hierarchical spatial
organization, rather than to hierarchy alone.

The descriptor rows isolate the two interfaces of Section~\ref{sec:promptdetails}. Removing the learned descriptor embedding degrades reconstruction from 1.41 to 1.63 dB and costs 2.3 points, since the decoder loses the anchoring needed to place tokens in the world frame. Removing only the textual descriptor leaves reconstruction unchanged at 1.41 dB, because the memory module is untouched, but costs 4.5 points, since the model can no longer identify which projected token corresponds to which addressable region. Removing both gives 69.3 and is the configuration labelled unordered memory elsewhere.

The two measures dissociate: the unordered variant has higher field RMSE than the flat variant, 1.89 against 1.72, yet a higher overall score, 69.3 against 66.4. RMSE measures how well the decoder recovers the posterior, while the reasoning score additionally depends on whether the model can address the right region, so we report both throughout. The single modality rows confirm complementarity. Removing the field encoder gives 4.83 dB and collapses quantitative and uncertainty scores to 41.3 and 38.9, while spatial questions survive at 71.2 because they depend largely on scene graph geometry. Removing the scene encoder leaves reconstruction nearly intact at 1.66 dB but reduces explanatory reasoning to 48.6, since causal attribution requires structural context.

\subsection{Hierarchical Tokens and Memory Objective}
\label{sec:ablationtokens}
Table \ref{tab:ablationtokens} evaluates removing individual support types under a fixed 118 token budget. Surviving parents absorb coverage and priority rules reallocate freed tokens, isolating the effect of missing supports rather than reduced memory capacity. The final row omits budget matching because only twelve coarse supports exist per nine room scene.

Each support type primarily benefits its target category. Epistemic tokens improve uncertainty by 10.1 points and spatial reasoning by 0.9. Boundary tokens boost spatial scores by 6.4 and explanatory by 5.3, indicating that structural discontinuities aid causal attribution. Object tokens improve explanatory scores by 4.4 and physics by 4.1, while descriptive performance remains stable because named entities already populate the scene graph. Removing patch supports drops counterfactual accuracy by 16.9 points since transition networks require localized data over coarse fallbacks. Using exclusively coarse supports preserves descriptive performance but severely degrades quantitative and counterfactual scores, indicating that coarse summaries are insufficient for the evaluated fine-grained quantitative and counterfactual tasks.

Table~\ref{tab:ablationlosses} isolates the three memory objective terms. Reconstruction is the most critical: removing it raises field error to 2.34 dB and drops overall performance by 10.9 points, as encoders discard unpenalized detail. Omitting pretraining entirely yields the worst results at 2.71 dB and 60.3 points. Removing the alignment and hierarchy objectives reduces the overall score by 4.3 and 3.1 points, respectively; these effects are measured independently and should not be assumed additive. Coefficient sweeps are flat across broad middle ranges, showing default values are effective though not uniquely optimal. However, excessive values restrict the representation. Setting $\lambda_{\mathrm{hier}}=0.5$ forces parent tokens too close to the weighted mean of their children, which suppresses local detail and increases field error to 1.71 dB.

\begin{table*}[t]
\centering
\caption{Token type ablation at a matched 118 realized tokens, and memory objective ablation. The coarse-only row is not budget matched because only twelve coarse supports exist.}
\label{tab:ablationtokens}
\small
\resizebox{\textwidth}{!}{%
\begin{tabular}{@{}lccccccc@{}}
\toprule
Variant & Tokens & Overall & Descriptive & Spatial & Quantitative & Uncertainty & Counterfactual \\
\midrule
\FLaME, all six types & 118 & $75.7\pm1.3$ & $72.8\pm0.9$ & $85.3\pm0.9$ & $80.2\pm1.3$ & $78.5\pm1.7$ & $74.2\pm2.5$ \\
$-$ epistemic tokens & 118 & $72.6\pm1.5$ & $72.3\pm1.1$ & $84.4\pm1.2$ & $78.6\pm1.6$ & $68.4\pm2.2$ & $72.1\pm2.7$ \\
$-$ boundary tokens & 118 & $73.1\pm1.4$ & $72.0\pm1.0$ & $78.9\pm1.7$ & $77.4\pm1.5$ & $76.9\pm1.9$ & $69.8\pm2.8$ \\
$-$ object tokens & 118 & $74.0\pm1.6$ & $73.2\pm1.3$ & $83.1\pm1.4$ & $79.0\pm1.7$ & $77.8\pm1.8$ & $70.6\pm2.6$ \\
$-$ patch tokens & 118 & $70.4\pm1.9$ & $71.8\pm1.5$ & $81.4\pm1.8$ & $70.1\pm2.4$ & $74.5\pm2.1$ & $57.3\pm3.2$ \\
$-$ room tokens & 118 & $71.3\pm1.8$ & $65.0\pm2.0$ & $80.6\pm1.9$ & $77.9\pm1.8$ & $73.1\pm2.2$ & $71.0\pm2.7$ \\
Global and room supports only & 12 & $62.1\pm2.6$ & $70.2\pm1.8$ & $71.4\pm2.6$ & $56.3\pm3.2$ & $58.7\pm3.1$ & $48.5\pm3.7$ \\
\bottomrule
\end{tabular}}
\end{table*}

\begin{table}[t]
\centering
\caption{Memory objective ablation. Defaults are $\lambda_{\mathrm{align}}=0.2$ and $\lambda_{\mathrm{hier}}=0.1$; both sweeps are flat over the stated interior band, with paired intervals including zero.}
\label{tab:ablationlosses}
\small
\begin{tabularx}{\linewidth}{@{}Xccl@{}}
\toprule
Variant & RMSE (dB) & Overall & Sweep \\
\midrule
Full objective & $1.41$ & $75.7\pm1.3$ & {--} \\
$-\;\mathcal{L}_{\mathrm{hier}}$ & $1.49$ & $72.6\pm1.6$ & flat on $[0.05,0.25]$ \\
$-\;\mathcal{L}_{\mathrm{align}}$ & $1.58$ & $71.4\pm1.8$ & flat on $[0.1,0.5]$ \\
$-\;\mathcal{L}_{\mathrm{rec}}$ & $2.34$ & $64.8\pm2.5$ & {--} \\
\bottomrule
\end{tabularx}
\end{table}

\subsection{Counterfactual Model and Re-simulation}
\label{sec:ablationcf}
The 45.9-point difference between FLaME and the factual-only PT baseline demonstrates the benefit of providing an explicit predicted intervention state, but it does not by itself isolate the counterfactual transition architecture because the PT baseline receives no edited-state representation. We therefore use the uniform-patch transition and estimated-graph analytic re-simulation rows in Table~\ref{tab:ablationcf} as the primary controlled comparisons. Table~\ref{tab:ablationcf} separates three questions. The uniform-patch transition controls for the transition architecture while changing only the spatial representation. Estimated-graph analytic re-simulation evaluates a realizable physics-based alternative using the information available to the embodied agent. Oracle re-simulation uses privileged geometry and material labels and therefore serves only as an upper bound. Because \FLaME contains a physics-based renderer, the rigorous baseline for evaluating the learned transition is explicit analytic re-simulation, parsing the intervention, applying it to the estimated scene graph, and re-rendering (Table~\ref{tab:ablationcf}). While an oracle re-simulator with ground-truth geometry and materials establishes a natural upper bound (outperforming the learned model 1.88 to 2.22 dB in RMSE), such privileged information is unavailable to an embodied agent. Restricted to the estimated graph and a default material prior, analytic re-simulation degrades to 3.04 dB. Relative to estimated-graph re-simulation with default materials, the learned transition recovers 76.6 percent of the oracle reasoning-score headroom and 70.7 percent of the oracle field-error headroom. By analyzing the RMSE deficit to the oracle, we find that geometry estimation (63 percent), rather than missing material properties (37 percent), is the dominant obstacle to analytic re-simulation. Crucially, the learned transition demonstrates superior robustness, particularly in the laboratory setting; whereas analytic re-rendering directly propagates every scene graph error into the predicted field, our transition network successfully generalizes across the distribution of imperfect posteriors produced during exploration. Internally, explicit intervention supervision is critical to this performance; removing the edit loss $\mathcal{L}_{\mathrm{edit}}$ degrades the score by 14.0 points, as the latent devolves into an unconstrained question representation rather than a specific edit. Ablations indicate that while the structured edit and continuous latent are partially redundant, explicit parameters provide the dominant signal, with the residual formulation contributing an additional 10.4 points. On the counterfactual category, hierarchical factual memory without the transition model scores 32.3, a 14.2 percent relative improvement over FT Llama 70B + PT at 28.3, yet it remains substantially below the full transition model at 74.2, confirming that our memory and counterfactual mechanisms are complementary rather than substitutable. Finally, we note that the transition function $\Phi_\theta$ outputs a deterministic predicted counterfactual field rather than a probabilistic belief, lacking predictive uncertainty, an asymmetry with the factual posterior that we discuss further in Section~\ref{sec:limitations}.

\begin{table*}[t]
\centering
\caption{Counterfactual prediction against explicit re-simulation. Simulation columns cover all 19 non-null classes; physical columns cover the five classes enacted in the laboratory, whose matched simulated reference is 2.19 dB rather than 2.22 dB. Latency is median time to construct one predicted counterfactual field.}
\label{tab:ablationcf}
\small
\resizebox{\textwidth}{!}{%
\begin{tabular}{@{}lccccccc@{}}
\toprule
\multirow{2}{*}{Variant} & \multicolumn{2}{c}{Simulation (19 classes)} & \multicolumn{2}{c}{Physical (5 classes)} & Needs material & Needs full & Latency \\
\cmidrule(lr){2-3}\cmidrule(lr){4-5}
 & RMSE (dB) & CF score & RMSE (dB) & CF score & labels & re-render & (ms) \\
\midrule
\FLaME transition network $\Phi_\theta$ & $2.22\pm0.10$ & $74.2\pm2.5$ & $2.35\pm0.25$ & $64.3\pm1.5$ & \xmark & \xmark & 31 \\
\midrule
Re-simulation, oracle geometry and materials & $1.88\pm0.07$ & $77.9\pm1.9$ & $2.04\pm0.19$ & $70.1\pm2.2$ & \cmark & \cmark & 640 \\
Re-simulation, estimated graph, oracle materials & $2.61\pm0.15$ & $69.8\pm2.8$ & $3.12\pm0.29$ & $59.4\pm3.1$ & \cmark & \cmark & 655 \\
Re-simulation, estimated graph, default materials & $3.04\pm0.21$ & $62.1\pm3.2$ & $3.87\pm0.34$ & $54.6\pm3.9$ & \xmark & \cmark & 648 \\
\midrule
Uniform patch transition (same $\Phi_\theta$) & $3.26\pm0.23$ & $51.3\pm3.6$ & $4.11\pm0.41$ & $43.8\pm4.2$ & \xmark & \xmark & 29 \\
$-\;\mathcal{L}_{\mathrm{change}}$ & $2.58\pm0.13$ & $68.4\pm2.9$ & $2.79\pm0.28$ & $58.7\pm3.3$ & \xmark & \xmark & 31 \\
$-\;\mathcal{L}_{\mathrm{edit}}$ (no intervention supervision) & $2.87\pm0.18$ & $60.2\pm3.4$ & $3.24\pm0.36$ & $50.9\pm4.0$ & \xmark & \xmark & 31 \\
$-\;z_{\mathrm{cf}}$ (structured edit only) & $2.44\pm0.12$ & $70.1\pm2.7$ & $2.63\pm0.26$ & $61.2\pm2.9$ & \xmark & \xmark & 30 \\
$-\;\hat e$ (continuous latent only) & $2.71\pm0.16$ & $65.7\pm3.0$ & $3.01\pm0.31$ & $55.8\pm3.5$ & \xmark & \xmark & 30 \\
$-$ residual formulation & $2.96\pm0.20$ & $63.8\pm3.1$ & $3.35\pm0.33$ & $52.4\pm3.8$ & \xmark & \xmark & 32 \\
No counterfactual model (factual memory only) & {--} & $32.3\pm3.1$ & {--} & $24.6\pm4.4$ & \xmark & \xmark & 0 \\
\bottomrule
\end{tabular}}
\end{table*}

\subsection{Intervention Encoder}
\label{sec:ablationintervention}

Table~\ref{tab:ablationintervention} evaluates intervention understanding over 12{,}500 questions across the twenty classes of Table~\ref{tab:interventions}. Because the encoder predicts both class and continuous parameters, a class-only language model comparison would be incomplete, so we include a structured-output baseline prompted to emit the full edit record as JSON.

\begin{table}[t]
\centering
\caption{Intervention encoder evaluation over 12{,}500 questions and 20 classes. Structured-output baselines emit edit type, entity, position, power change, and material as one JSON record.}
\label{tab:ablationintervention}
\small
\resizebox{\linewidth}{!}{%
\begin{tabular}{@{}lcccc@{}}
\toprule
Method & Class acc.\ (\%) & Param.\ nMAE & Invalid (\%) & Latency (ms) \\
\midrule
\FLaME intervention encoder & $88.6\pm0.9$ & $0.071\pm0.006$ & $0.0$ & 8 \\
Llama 70B, class only & $93.4\pm1.1$ & {--} & $1.4$ & 1240 \\
Llama 70B, structured output & $91.8\pm1.2$ & $0.118\pm0.010$ & $5.9$ & 1610 \\
Qwen 7B, structured output & $79.4\pm1.7$ & $0.207\pm0.018$ & $12.3$ & 265 \\
$-$ memory conditioning & $79.2\pm1.4$ & $0.128\pm0.011$ & $0.0$ & 6 \\
$-$ parameter supervision & $87.9\pm1.2$ & $0.243\pm0.019$ & $0.0$ & 8 \\
\midrule
\multicolumn{5}{@{}l}{\textit{\FLaME encoder by intervention group}} \\
\quad Parametric (1--5) & $91.2\pm1.0$ & $0.058\pm0.005$ & $0.0$ & 8 \\
\quad Geometric (6--9) & $86.4\pm1.3$ & $0.094\pm0.008$ & $0.0$ & 8 \\
\quad Topological (10--19) & $87.1\pm1.2$ & $0.066\pm0.007$ & $0.0$ & 8 \\
\quad Null (20) & $96.8\pm0.6$ & {--} & $0.0$ & 8 \\
\bottomrule
\end{tabular}}
\end{table}

The encoder is 4.8 points less accurate at class prediction than a 70B model prompted with class descriptions alone, and we do not present this as a modelling advantage. When the same backbone must emit the complete edit record, class accuracy falls to 91.8, parameter error is 66 percent higher than the encoder's, and 5.9 percent of outputs are structurally invalid. The encoder is retained because it produces the parameters the transition network consumes, emits no invalid outputs, and requires 8 ms rather than 1610 ms; since a counterfactual field is reconstructed at every step, a 70B call for this purpose would add roughly 16 seconds to a ten step episode. The efficiency claim should be read as this latency and validity comparison, not as an accuracy claim.

Removing memory conditioning reduces class accuracy by 9.4 percentage points, since resolving references such as the router in the hall requires the current scene. Parameter supervision has little effect on edit-class accuracy but reduces normalized parameter MAE from 0.243 to 0.071, a factor of approximately 3.4. Null detection is the most reliable case at 96.8 percent, which matters because a false trigger fabricates an intervention the question never proposed; the false trigger rate is 1.8 percent and the missed trigger rate 3.1 percent. Geometric interventions are weakest at 86.4 percent, with the dominant confusion between relocating a source and relocating an object, which co-occurs with questions naming an entity carrying both roles. We report this as an observed correlation rather than a demonstrated cause.

\subsection{Effect of the Sensing-Objective Coefficient}
\label{sec:ablationllm}

We first state what $\lambda_{\mathrm{n}}$ controls, because the sign of its effect is otherwise counterintuitive. The soft target $q^{\IG}_{j,t}(r)$ is normalized over the candidate set $\mathcal{R}_{j,t}$ and applied only at steps $t<l_j$, that is, only where the reference episode continued sensing. The term supervises \emph{which} region to sense given that the agent senses, not \emph{whether} to sense. Increasing $\lambda_{\mathrm{n}}$ sharpens region choice, the required evidence arrives sooner, and episodes shorten. This is the mechanism behind the reduction in steps and is consistent with the written objective rather than opposed to it.

\begin{table*}[t]
\centering
\caption{Grounding ablation and sensing-coefficient sweep. Steps denotes completed high-level navigation actions before the final answer, consistent with $l_i$ in the embodied score of Eq.~\eqref{eq:embodied}.}
\label{tab:ablationllm}
\small
\resizebox{\textwidth}{!}{%
\begin{tabular}{@{}lcccccc@{}}
\toprule
Variant & Overall & Embodied & Counterfactual & Steps & Measurements & Invalid action (\%) \\
\midrule
\FLaME, full grounding & $75.7\pm1.3$ & $65.9\pm1.8$ & $74.2\pm2.5$ & $4.1\pm0.4$ & $43\pm6$ & $0.7\pm0.2$ \\
$-$ learned descriptor embedding & $73.4\pm1.5$ & $63.8\pm2.0$ & $70.8\pm2.8$ & $4.2\pm0.4$ & $44\pm6$ & $0.8\pm0.3$ \\
$-$ textual descriptor & $71.2\pm1.7$ & $61.0\pm2.2$ & $69.4\pm2.9$ & $4.4\pm0.5$ & $47\pm7$ & $2.9\pm0.6$ \\
$-$ state embeddings & $73.0\pm1.5$ & $63.4\pm2.0$ & $66.8\pm2.9$ & $4.2\pm0.4$ & $44\pm6$ & $0.9\pm0.3$ \\
$-$ terminal-answer supervision & $66.1\pm2.2$ & $56.2\pm2.6$ & $58.4\pm3.4$ & $5.3\pm0.7$ & $52\pm9$ & $2.1\pm0.6$ \\
Frozen LLM adapters & $61.4\pm2.5$ & $51.9\pm3.0$ & $54.7\pm3.8$ & $6.1\pm0.8$ & $57\pm10$ & $4.8\pm1.1$ \\
$-$ terminal supervision and frozen adapters & $58.3\pm2.8$ & $47.6\pm3.3$ & $49.1\pm4.1$ & $6.8\pm0.9$ & $61\pm11$ & $6.4\pm1.4$ \\
\midrule
$\lambda_{\mathrm{n}}=0.00$ & $73.9\pm1.6$ & $54.2\pm2.7$ & $72.6\pm2.7$ & $7.6\pm0.8$ & $68\pm10$ & $1.1\pm0.3$ \\
$\lambda_{\mathrm{n}}=0.25$ & $75.0\pm1.4$ & $62.8\pm2.0$ & $73.8\pm2.6$ & $4.9\pm0.5$ & $50\pm7$ & $0.8\pm0.2$ \\
$\lambda_{\mathrm{n}}=0.50$ (default) & $75.7\pm1.3$ & $65.9\pm1.8$ & $74.2\pm2.5$ & $4.1\pm0.4$ & $43\pm6$ & $0.7\pm0.2$ \\
$\lambda_{\mathrm{n}}=1.00$ & $74.4\pm1.5$ & $66.3\pm1.7$ & $72.9\pm2.6$ & $3.4\pm0.4$ & $37\pm5$ & $0.7\pm0.2$ \\
$\lambda_{\mathrm{n}}=2.00$ & $70.1\pm2.0$ & $64.0\pm2.1$ & $68.5\pm2.9$ & $2.6\pm0.3$ & $29\pm5$ & $0.6\pm0.2$ \\
\midrule
LoRA rank, overall score & \multicolumn{6}{l}{rank 8: $72.1\pm1.8$; \quad rank 16: $74.6\pm1.5$; \quad rank 32: $75.7\pm1.3$ (default); \quad rank 64: $75.9\pm1.4$ (rank 64 matches rank 32 at twice the parameters)} \\
\bottomrule
\end{tabular}}
\end{table*}

\begin{figure}[t]
\centering
\includegraphics[width=\columnwidth]{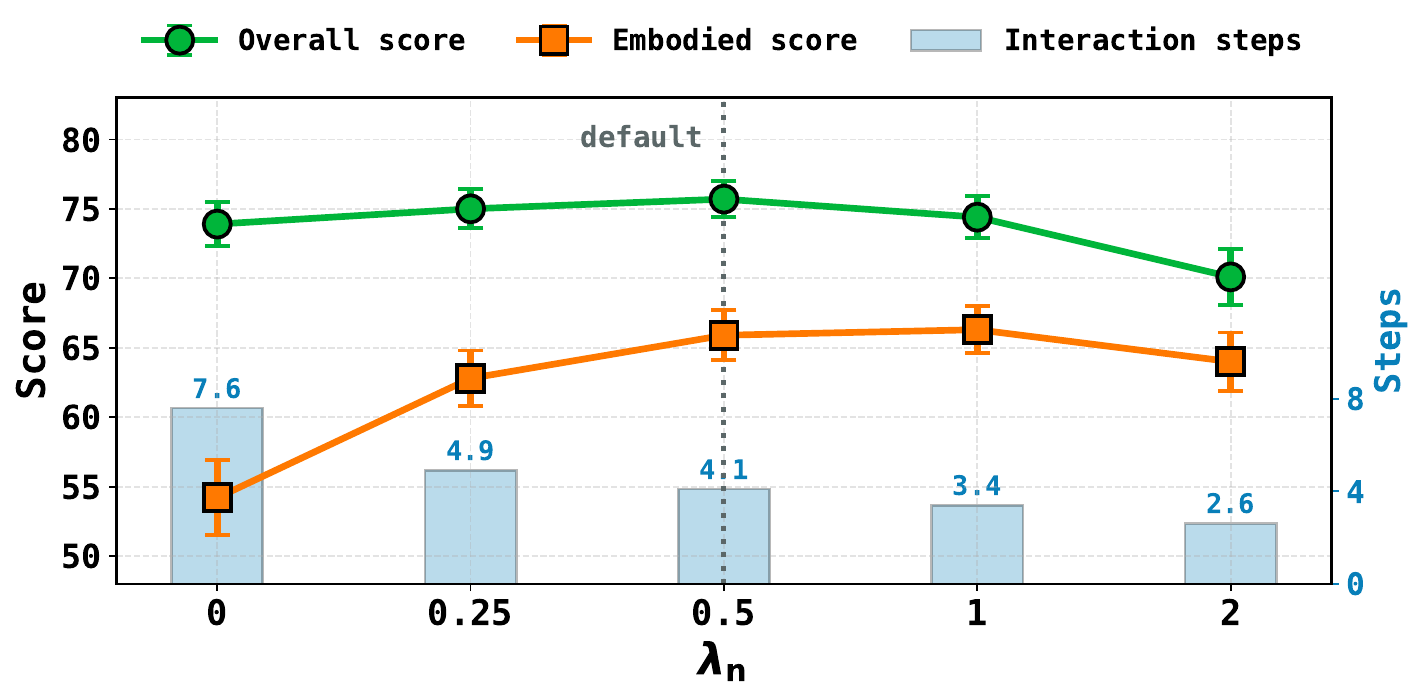}
\caption{Effect of the sensing-target coefficient. Answer quality peaks at $\lambda_{\mathrm{n}}=0.5$ while the interaction-discounted embodied score peaks at $\lambda_{\mathrm{n}}=1.0$; the paired interval on that embodied difference includes zero.}
\label{fig:lambda}
\end{figure}

Table~\ref{tab:ablationllm} reports the grounding ablation together with the sensing-coefficient sweep. Removing the textual descriptor raises the invalid action rate from 0.7 to 2.9 percent. State embeddings contribute little overall but 7.4 points to the counterfactual category; their only function is to distinguish an observed field from a predicted one, and conflating the two produces answers asserting an intervention effect as measured evidence. Terminal supervision and adapter training are separated into three rows because a combined row would not attribute the effect: removing terminal supervision alone costs 9.6 points, freezing adapters alone costs 14.3, and removing both costs 17.4, less than the sum, so the two mechanisms overlap.

The sweep is non-monotonic, as plotted in Figure~\ref{fig:lambda}. Answer quality peaks at $\lambda_{\mathrm{n}}=0.5$ while the embodied score is marginally higher at $1.0$, 66.3 against 65.9, with a paired interval including zero. Sharper targeting shortens episodes from 4.1 to 3.4 steps, improving the efficiency discount slightly faster than it degrades the answer, until the effect reverses at $2.0$ where the auxiliary term dominates the gradient, the terminal answer head is undertrained, and 5.6 points are lost. We select 0.5 on validation using the overall score and note that a deployment prioritizing sensing cost would reasonably prefer 1.0. Setting $\lambda_{\mathrm{n}}=0$ leaves answer quality nearly intact at 73.9 but raises episodes from 4.1 to 7.6 steps and measurements from 43 to 68, because region choice is unguided. The auxiliary objective primarily improves sensing efficiency and region targeting; its effect on raw answer quality is comparatively small over the tested middle range.

\subsection{Sensing Policy Comparison}
\label{sec:ablationsensing}

The main paper compares question directed selection against global greedy sampling, which confounds two factors because the greedy baseline has no access to question relevance. Table~\ref{tab:ablationsensing} adds a heuristic intermediate restricting greedy information gain to the rooms referenced by the question.

\begin{table}[t]
\centering
\caption{Sensing policy ablation under a common budget $L=10$. All policies share the planner and local uncertainty sampler and differ only in region selection. The oracle row supplies the ground-truth relevance set and applies estimated information gain within it; it does not use future observations or ground-truth answers. Embodied columns vary the efficiency coefficient $\lambda$.}
\label{tab:ablationsensing}
\small
\resizebox{\linewidth}{!}{%
\begin{tabular}{@{}lcccccc@{}}
\toprule
\multirow{2}{*}{Region selection policy} & \multirow{2}{*}{Overall} & \multicolumn{3}{c}{Embodied score} & \multirow{2}{*}{Meas.} & \multirow{2}{*}{Dist.\ (m)} \\
\cmidrule(lr){3-5}
 & & $\lambda{=}0.25$ & $\lambda{=}0.5$ & $\lambda{=}1.0$ & & \\
\midrule
Random observed region & $54.8\pm3.1$ & $46.1$ & $42.0$ & $35.4$ & $74\pm11$ & $41.6\pm5.2$ \\
Global greedy information gain & $62.3\pm2.2$ & $56.4$ & $51.5$ & $43.7$ & $71\pm9$ & $38.4\pm4.1$ \\
Question restricted greedy IG & $68.7\pm1.9$ & $63.4$ & $58.8$ & $52.4$ & $52\pm7$ & $27.9\pm3.3$ \\
\FLaME learned region selection & $75.7\pm1.3$ & $70.4$ & $65.9$ & $60.5$ & $43\pm6$ & $22.3\pm2.8$ \\
\midrule
Oracle relevance set, estimated IG & $78.4\pm1.1$ & $74.1$ & $69.2$ & $63.8$ & $38\pm5$ & $19.8\pm2.4$ \\
\bottomrule
\end{tabular}}
\end{table}

At $\lambda=0.5$, \FLaME improves the embodied score from 51.5 to 65.9, an absolute gain of 14.4 points or a 28.0 percent relative improvement, while using 39.4 percent fewer measurements and reducing travel by 41.9 percent, reproducing the main paper. The question-restricted greedy baseline recovers 7.3 of these 14.4 points, and learned region selection contributes the remaining 7.1 points, so question relevance and learned selection contribute comparably. The residual difference is associated with the learned region-selection policy under the shared planner and local sampler, which reaches regions the heuristic cannot express, including regions not named in the question but lying on the propagation path between a source and a named room. Reporting the heuristic keeps the residual contribution of the learned policy explicit rather than absorbing it into the headline number. Method ordering is preserved at every efficiency coefficient, and the \FLaME margin over global greedy grows from 14.0 to 16.8 points as the penalty strengthens, since \FLaME uses fewer interactions.

The oracle row supplies the ground truth relevance set and then applies the same estimated information gain within it, using no ground truth answers or future measurements. \FLaME reaches 75.7 against this ceiling of 78.4, so region selection is not the dominant remaining error source. The relevance set used in training identifies regions whose observations may affect the answer and provides no target answer, target value, or optimal sequence; it contains one room for 41 percent of questions, two or three for 47 percent, and four or more for 12 percent, and 23 percent of questions include a region not explicitly named in the text.

\subsection{Robustness}
\label{sec:ablationrobust}

\begin{figure}[t]
\centering
\includegraphics[width=\columnwidth]{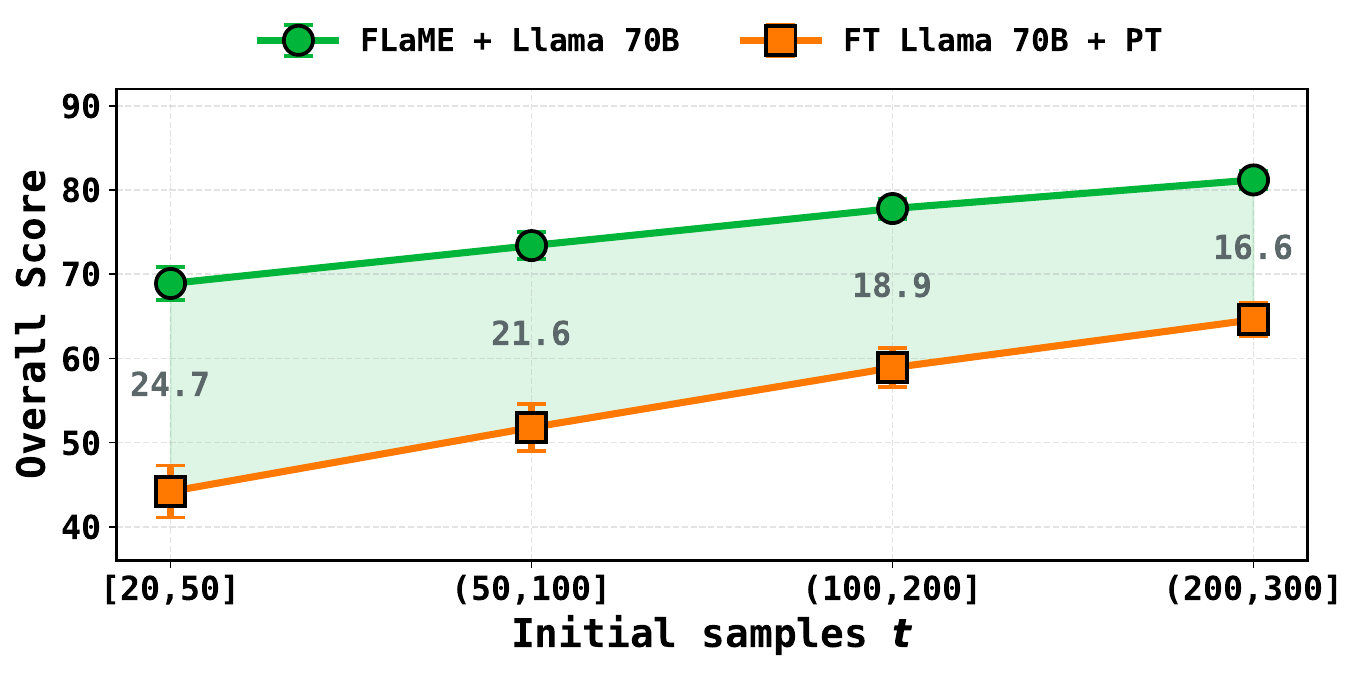}
\caption{Performance by initial sampling density, with the gap annotated. The margin is widest in the sparsest regime, so reporting only well sampled results would understate the contribution of the representation.}
\label{fig:density}
\end{figure}

\begin{table}[t]
\centering
\caption{Robustness across sampling density and utilized backbone scale.}
\label{tab:robust}
\small
\begin{tabularx}{\linewidth}{@{}Xccc@{}}
\toprule
Condition & \FLaME & FT + PT & Gap \\
\midrule
\multicolumn{4}{@{}l}{\textit{Initial sampling density}} \\
\quad $t\in[20,50]$ & $68.9\pm2.0$ & $44.2\pm3.1$ & $24.7$ \\
\quad $t\in(50,100]$ & $73.4\pm1.6$ & $51.8\pm2.8$ & $21.6$ \\
\quad $t\in(100,200]$ & $77.8\pm1.2$ & $58.9\pm2.3$ & $18.9$ \\
\quad $t\in(200,300]$ & $81.2\pm1.1$ & $64.6\pm2.0$ & $16.6$ \\
\midrule
\multicolumn{4}{@{}l}{\textit{Backbone}} \\
\quad Llama 8B & $70.3\pm1.8$ & $52.4\pm2.6$ & $17.9$ \\
\quad Qwen 7B & $72.9\pm1.9$ & $55.8\pm2.2$ & $17.1$ \\
\quad Qwen 32B & $74.5\pm1.5$ & $57.1\pm2.3$ & $17.4$ \\
\quad Llama 70B & $75.7\pm1.3$ & $55.3\pm2.5$ & $20.4$ \\
\bottomrule
\end{tabularx}
\end{table}

The density gap narrows monotonically from 24.7 points below 50 samples to 16.6 above 200, as shown in Figure~\ref{fig:density}. When the posterior is well determined everywhere, representation organization matters less because any reasonable serialization conveys nearly the same field; the contribution is therefore largest in the regime an embodied agent occupies at the start of a task. Across backbones ranging from 7--8B to 70B parameters, the gain remains between 17.1 and 20.4 points, so it is a property of the representation rather than of a particular model: the 8B and 70B baselines differ by 2.9 points, while adding hierarchical memory to the 8B backbone exceeds the 70B baseline by 15.0 points. The 20.4-point value corresponds to the matched Llama 70B comparison, whereas the 19.9-point figure is the difference from the strongest overall baseline in Table~1 of the main paper.

\subsection{Deterministic and Controlled Judging}
\label{sec:validitydeterministic}

Every response is independently scored with the deterministic tolerance rules of Table~\ref{tab:tolerances}, which require no judgement. Explanatory questions ask for a ranked decomposition of causal contributions and therefore do not admit a single scalar deterministic correctness rule, so they are excluded from both columns of Table~\ref{tab:validity}. Both the deterministic and judge columns are computed on exactly this six-category subset, with category weighting following the dataset distribution. Because a language model judge may reward specificity independently of correctness, and \FLaME produces systematically more specific answers, we also pass every answer through a neutral rewriter mapping content into a fixed template with uniform numeric precision, hedging, and sentence structure.

\begin{table}[t]
\centering
\caption{Deterministic tolerance accuracy against judge score on the six category deterministic subset, and judge scores after style normalization.}
\label{tab:validity}
\small
\resizebox{\linewidth}{!}{%
\begin{tabular}{@{}lcccc@{}}
\toprule
\multirow{2}{*}{Category} & \multicolumn{2}{c}{\FLaME} & \multicolumn{2}{c}{FT Llama 70B + PT} \\
\cmidrule(lr){2-3}\cmidrule(lr){4-5}
 & Determ. & Judge & Determ. & Judge \\
\midrule
Descriptive & $74.1$ & $72.8$ & $68.6$ & $67.5$ \\
Spatial & $86.9$ & $85.3$ & $68.0$ & $67.2$ \\
Quantitative & $78.4$ & $80.2$ & $56.1$ & $58.4$ \\
Uncertainty & $76.2$ & $78.5$ & $58.7$ & $60.4$ \\
Physics & $69.8$ & $71.5$ & $51.9$ & $53.6$ \\
Counterfactual & $71.5$ & $74.2$ & $26.9$ & $28.3$ \\
\midrule
Six-category subset & $74.6$ & $75.7$ & $53.7$ & $55.3$ \\
Style normalized judge & \multicolumn{2}{c}{$74.9\pm1.4$} & \multicolumn{2}{c}{$54.8\pm2.6$} \\
\bottomrule
\end{tabular}}
\end{table}

The deterministic and judge subset gaps are 20.9 and 20.4 points, and the style normalized gap is 20.1. The judge is neither the source of the reported difference nor inflating it through a preference for specificity; style accounts for at most 0.3 points.

\subsection{Calibration and Statistical Protocol}
\label{sec:validitystats}

The system uses posterior variance for epistemic tokens, sensing targets, stopping decisions, and uncertainty questions, so field error alone does not validate it. Empirical coverage of the nominal 90 percent predictive interval is 0.83, 0.87, 0.89, and 0.91 across the four density bins of Table~\ref{tab:robust}, with negative log predictive densities of 2.41, 2.08, 1.86, and 1.71. The posterior is close to nominal above 100 observations and overconfident below 50, consistent with the isotropic covariance being least appropriate when few observations constrain the length scale, and with the Gaussian Process misspecification failures. We therefore describe the posterior as approximately calibrated above 100 observations and avoid the unqualified term elsewhere.

Human validation uses a independent annotator over 1{,}100 blinded answers, stratified to draw equally from each method and proportionally to the category distribution within each method, sampled from 10 environments. Annotators saw the deterministic reference but not the method identity, the trajectory, or each other's scores, and disagreements were not adjudicated, since the analysis requires the raw agreement rate. The judge obtained Spearman correlations of 0.81 and 0.79 with annotators A and B, while the inter-annotator correlation was 0.86; judge to human agreement therefore approaches the observed inter-annotator agreement for this set.

The independent unit for dispersion is the evaluation scene, since questions from one scene share geometry, field structure, and posterior. The measured ratio between clustered and unclustered standard errors on the overall score is 2.7. Comparisons are paired scene-level differences summarized with 95 percent bootstrap intervals over 10{,}000 resamples: the headline comparison gives $[18.6,22.1]$ points, \FLaME against question restricted greedy sensing gives $[5.0,9.4]$ embodied points, and $\lambda_{\mathrm{n}}=0.5$ against $1.0$ gives $[-1.9,1.1]$, which includes zero. Because decoding and judging both run at temperature zero and the judge was not rerun across trials, trial variance arises from sensing-policy stochasticity, measurement-noise realizations, and paraphrase sampling.

\section{Physical Experiment Protocol}
\label{sec:realworld}

The physical evaluation mixes two different kinds of experiment, and we separate them explicitly because they support different claims. Table~\ref{tab:physicalprotocol} summarizes the experiment accounting for each system. Each executed episode begins from its trajectory's initial data plane and robot pose, and every navigation action the model selects is physically carried out: the TurtleBot2e drives the planned route, collects RSSI and RGB-D along the way, and the data plane is updated before the next decision. These 180 episodes per system are genuine closed-loop question-conditioned navigation and are the only basis for the embodied score. Both systems start each trial from the same initial data plane and pose, so trajectories are paired at initialization; after the first action the two systems visit different locations by construction, so the pairing is on initial conditions rather than on collected observations.

\begin{table}[t]
\centering
\caption{Physical experiment accounting, per system. Executed episodes are the sole basis for the embodied score and for the physical rows of Table~1 in the main paper.}
\label{tab:physicalprotocol}
\small
\begin{tabularx}{\linewidth}{@{}Xc@{}}
\toprule
Quantity & Value \\
\midrule
Initial conditions & 3 \\
Seeds per condition & 5 \\
Trajectory initializations & 15 \\
Question-conditioned executed episodes & $15\times12=180$ \\
Replay-evaluated questions & $15\times48=720$ \\
Dense reference collections & 5 (one per enacted intervention) \\
Statistical unit, field metrics & trajectory \\
Statistical unit, reasoning scores & episode, clustered by trajectory \\
\bottomrule
\end{tabularx}
\end{table}

The remaining 48 questions per trajectory are answered against the final data plane of the executed episodes with no further motion. This is fixed-evidence reasoning over real perception, not closed-loop navigation, and it is reported separately: \FLaME reaches 63.9 and the baseline 41.8, closely paralleling the simulated fixed-evidence values of 62.6 and 40.3. We do not describe these questions as embodied evaluation, and no embodied score is computed for them.

The three initial conditions are an empty plane at $t=0$ with no semantic scene graph, where provisional frontier regions are used until rooms are observed; an under sampled plane at $t=50$ with six observed rooms; and a well sampled plane at $t=150$ with eight observed rooms. Physical counterfactual tests cover a null condition, source relocation, source addition, an opened door, and a closed door. Every intervention is enacted in the laboratory before its dense reference field is collected, so the physical counterfactual target is a measured field rather than a simulator output. For the physical oracle re-simulation rows of Table~\ref{tab:ablationcf}, oracle geometry comes from the manually surveyed floorplan and material labels from manual annotation of walls and large objects using the eight class vocabulary; attenuation coefficients, source power, and the path loss exponent are simulator defaults and are not fitted to laboratory measurements, and the dense reference field is used only for evaluation.

The factual memory reaches $1.51\pm0.20$ dB RMSE, 7.1 percent above simulation. Counterfactual prediction reaches $2.35\pm0.25$ dB, 7.3 percent above the matched five class simulated subset of 2.19 dB. As the observed scene grows from four to eight rooms, the baseline decreases from 50.3 to 39.2, a 22.1 percent relative decrease, while \FLaME decreases from 72.4 to 69.3, a 4.3 percent decrease. The building is unchanged across that comparison; only the extent of the observed scene differs.

\subsection{Detailed Answer-Level Reasoning Analysis}
Table~\ref{tab:llm-answer-comparison} reports a per-question comparison over
$28$ held-out queries, four from each of the seven reasoning categories, scored
by an LLM judge on a $0$--$10$ scale.  The difference is one of grounding
rather than fluency: FLaME names the correct room, door or corner in every
question and reports quantities that track the ground truth to within a few
tenths of a dB, whereas the baseline produces well-formed but unsupported
answers, recovering the qualitative trend while omitting or misestimating the
numbers, and occasionally selecting the wrong entity, as in the door-contrast
and doorway-ridge questions. The margin is widest on descriptive and spatial
readout ($8.25$ and $8.00$ versus $5.88$ and $5.38$), where the field estimate
can be queried directly, and narrowest on counterfactual intervention
($6.63$ versus $4.38$), which requires predicting the effect of a change to the
environment and remains the hardest category for both systems.

\section{Computational Cost}
\label{sec:cost}

Although the projected memory sequence adds only 64 tokens relative to PT,
the textual descriptors accompanying these tokens increase the complete
serialized context. We therefore report both the complete context length
and measured end-to-end inference latency. As shown in Table~\ref{tab:contextlength},
FLaME increases per-action latency by 11.0\% for factual questions and
18.2\% for counterfactual questions relative to PT.  Table~\ref{tab:contextlength} reports measured tokenizer counts over the
test set, including the system instruction, question, robot state, valid
region list, serialized scene graph, demonstrations, memory descriptors,
projected memory placeholders, and output grammar. The flattened posterior baseline decimates the evaluation raster to $48\times48$ per channel before serialization at one decimal place, since serializing the full grid would exceed every backbone's context window; this decimation is applied identically for all backbones. 

\begin{table}[t]
\centering
\caption{Measured complete context length over the test set.
The attention-only ratio is a theoretical quadratic proxy and
must not be interpreted as measured end-to-end computation.}
\label{tab:contextlength}
\small
\resizebox{\linewidth}{!}{%
\begin{tabular}{@{}lccccc@{}}
\toprule
Representation & Mean & Std & Max & Attention-only & Overall \\
\midrule
Flattened posterior (FP) & 13{,}480 & 640 & 15{,}110 & $\times45.1$ & $51.7$ \\
Patch tokens (PT) & 1{,}986 & 84 & 2{,}190 & $\times1.00$ & $55.3$ \\
\FLaME, minimal descriptor & 2{,}680 & 190 & 3{,}240 & $\times1.82$ & $71.2$ \\
\FLaME, compact descriptor & 4{,}686 & 410 & 5{,}930 & $\times5.57$ & $74.8$ \\
\FLaME, full descriptor & 7{,}990 & 720 & 10{,}060 & $\times16.2$ & $75.7$ \\
\bottomrule
\end{tabular}}
\end{table}

\begin{figure}[t]
\centering
\includegraphics[width=\columnwidth]{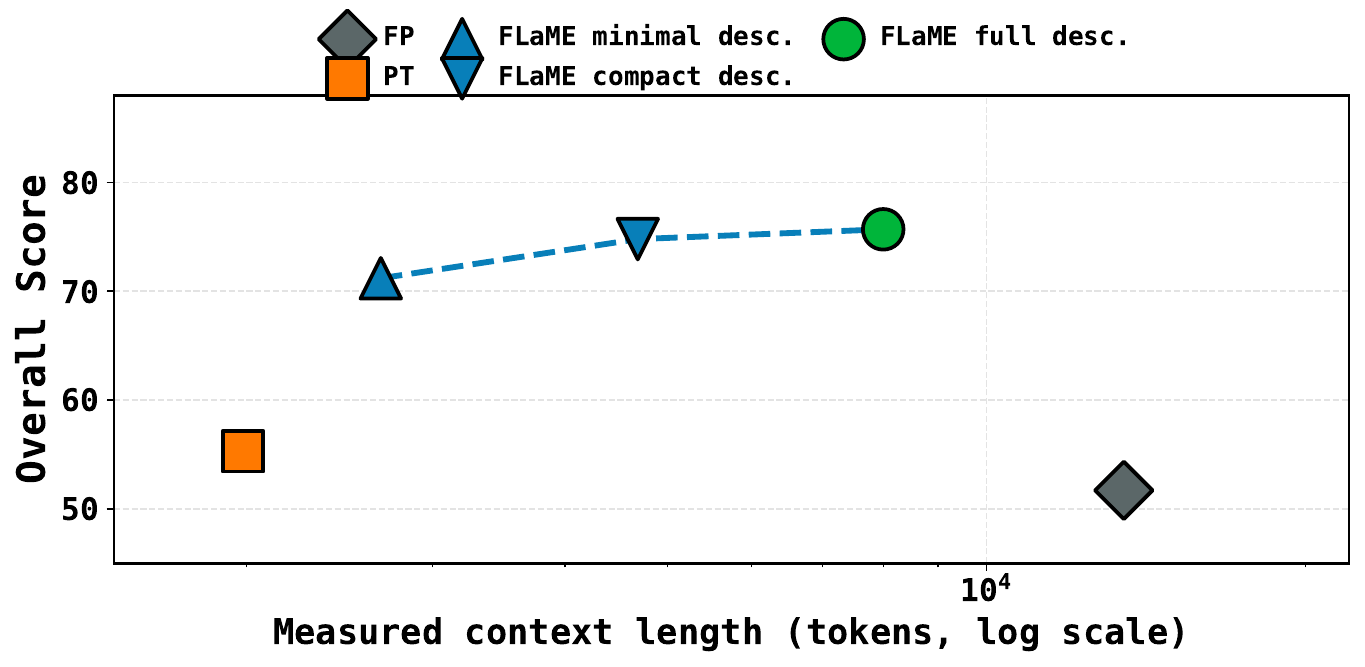}
\caption{Measured context length against overall score. The descriptor format, not the projected token count, determines context cost. The flattened posterior baseline is both the longest and the weakest representation.}
\label{fig:context}
\end{figure}

Because each projected memory token adds only a single placeholder to the prompt, the projected-token count alone increases by 64 tokens over the patch-token baseline. This projected-token-only view excludes the textual descriptors that accompany each token and therefore substantially underestimates the complete context. When all prompt components are tokenized, full-descriptor \FLaME uses $7{,}990/1{,}986\approx4.0\times$ the patch-token context, with the increase driven by descriptor text rather than by the additional projected tokens. The complete measured tokenizer counts in Table~\ref{tab:contextlength}, rather than the difference in projected memory-token counts alone, should therefore be used when interpreting context cost. Figure~\ref{fig:context} shows the resulting trade-off: a compact descriptor carrying only type, parent, label, centroid, mean, and standard deviation reaches 74.8 at 59 percent of the context, and a minimal descriptor carrying index and type reaches 71.2 at 34 percent, reproducing the textual descriptor ablation of Table~\ref{tab:ablationmemory}. The minimal-descriptor variant therefore provides a lower-cost operating point, retaining an overall score of 71.2 at 2{,}680 mean context tokens. The flattened posterior baseline remains the longest representation at 13{,}480 tokens while scoring lowest, so \FLaME is the more compact of the two representations that expose the full posterior.

Measured end to end latency is the more informative cost, because total computation is dominated by terms linear in sequence length and because the baselines also perform GP updates and planning. Per action wall clock time on a single A100 is 1{,}180 ms for the fine tuned patch token baseline, 1{,}310 ms for \FLaME on a factual question, and 1{,}395 ms on a counterfactual question, giving incremental overheads of 11.0 and 18.2 percent. Of the \FLaME specific cost, memory construction requires 47 ms, intervention encoding 8 ms, and the counterfactual transition 31 ms; the Gaussian Process update at 34 ms and planning at 22 ms are common to both systems and are not counted as overhead. A single constrained action-generation call from the 70B backbone accounts for the remainder.

Consequently, projected memory-token count should not be
used as a proxy for complete language-model context or total
computational cost. Full-descriptor FLaME uses approximately
$4.0\times$ the complete context of PT, although the measured
end-to-end per-action latency increases by only $11.0\%$ for
factual questions and $18.2\%$ for counterfactual questions.
The difference arises because end-to-end execution includes
operations that scale approximately linearly with sequence
length, while the quadratic attention-only ratio does not
capture the complete runtime of modern autoregressive
inference.

\section{Limitations of FLaME}
\label{sec:limitations}
Across 500 episodes scoring below 5, the main failures are premature answering (24\%), scene-graph errors (22\%), GP misspecification (18\%), region-selection errors (14\%), intervention parsing errors (11\%), and numeric formatting errors (11\%). Premature answers typically occur in close threshold comparisons while a relevant region remains uncertain. Scene-graph failures mainly involve missed or merged room boundaries, while GP errors arise from oversmoothing sharp multipath-induced shadow boundaries. Lowering $\lambda_{\mathrm{n}}$ to 0.25 reduces premature answering from 24\% to 16\%, but decreases the embodied score by 3.1 points. Question templates are admitted only when all required evidence is available in the data plane or explicitly stated in the intervention. Because material identity is not included, material-based edits must name the affected entity. This check rejected 31 of 450 initial templates (6.9\%), which were rewritten to use explicit references such as ``remove the metal shelving unit in Room 3.''

The current evaluation considers WiFi RSSI only. The counterfactual model predicts an edited field without calibrated uncertainty, so its output is described as a predicted counterfactual field rather than a probabilistic belief. It is limited to the predefined intervention space, degrades on unseen edit compositions, and does not establish causal identifiability. The physical study uses one robot, one laboratory, and 15 trajectory initializations producing 180 executed episodes; it demonstrates transfer without physical training but not generalization across buildings, radio conditions, or platforms. This approach can not work for spatio-temporal processes. Finally, an physics based oracle re-simulator with ground-truth geometry and materials performs better than the learned transition, so our claim is that FLaME approaches oracle performance using realizable observations rather than surpassing exact physics.
\section{Summary}

At a matched 118-token budget, the 20.4-point difference between FLaME and FT Llama 70B + PT decomposes into 11.1 points from learned scene-field fusion and an additional 9.3 points from hierarchical supports with parent-child consistency. The controlled counterfactual evaluation shows that the learned transition outperforms both a uniform-patch transition using the same architecture and realizable analytic re-simulation using an estimated scene graph, while remaining below oracle re-simulation with privileged geometry and materials. The sensing-policy evaluation further separates the benefit of question-relevance restriction from learned region selection. Deterministic tolerance scoring, style-normalized judging, one independent human annotator, calibration analysis, and scene-clustered bootstrap intervals preserve the principal performance differences. Complete tokenizer measurements show that textual descriptors, rather than projected memory-token count alone, dominate context cost.

\clearpage
\onecolumn


\providecommand{\score}[1]{\textbf{#1}}


\providecommand{\humanicon}{}

\renewcommand{\humanicon}{%
  \IfFileExists{human_icon.png}{%
    \raisebox{-0.22\height}{%
      \includegraphics[
        height=3.2ex,
        keepaspectratio
      ]{human_icon.png}%
    }%
  }{%
    \begin{tikzpicture}[
      baseline=-1.5ex,
      x=1.25ex,
      y=1.25ex
    ]
      \fill[gray!25] (0,0) circle (1.5);

      \fill[gray!55]
        (0,0.48) circle (0.50);

      \fill[gray!75]
        (-0.52,0.75)
        -- (-0.62,1.05)
        -- (-0.20,0.94)
        -- (0.08,1.10)
        -- (0.58,0.94)
        -- (0.50,0.62)
        -- cycle;

      \fill[gray!55]
        (-0.16,0.12) rectangle (0.16,-0.24);

      \fill[gray!80,rounded corners=0.10ex]
        (-0.82,-1.22) rectangle (0.82,-0.18);
    \end{tikzpicture}%
  }%
}


\providecommand{\roboticon}{}

\renewcommand{\roboticon}{%
  \IfFileExists{robot_icon.png}{%
    \raisebox{-0.22\height}{%
      \includegraphics[
        height=3.2ex,
        keepaspectratio
      ]{robot_icon.png}%
    }%
  }{%
    \begin{tikzpicture}[
      baseline=-1.5ex,
      x=1.25ex,
      y=1.25ex
    ]
      \fill[gray!45] (0,0) circle (1.5);

      \fill[white,rounded corners=0.13ex]
        (-0.68,0.25) rectangle (0.68,1.02);

      \fill[gray!70,rounded corners=0.10ex]
        (-0.46,0.53) rectangle (0.46,0.80);

      \fill[gray!85]
        (-0.88,0.45) rectangle (-0.68,0.90);

      \fill[gray!85]
        (0.68,0.45) rectangle (0.88,0.90);

      \fill[white,rounded corners=0.13ex]
        (-0.80,-1.18) rectangle (0.80,0.06);

      \fill[gray!60]
        (-0.42,-0.80) rectangle (0.42,-0.20);

      \fill[gray!85]
        (0,-0.30)
        -- (-0.21,-0.66)
        -- (0.21,-0.66)
        -- cycle;
    \end{tikzpicture}%
  }%
}

\clearpage
\onecolumn

\begingroup

\fontsize{7.1}{8.5}\selectfont
\setlength{\tabcolsep}{2.1pt}
\renewcommand{\arraystretch}{1.10}

\setlength{\LTleft}{0pt}
\setlength{\LTright}{0pt}
\setlength{\LTpre}{0pt}
\setlength{\LTpost}{0pt}
\setlength{\LTcapwidth}{\textwidth}

\noindent

\vspace{1.5mm}

\begin{longtable}{
@{}
>{\centering\arraybackslash}p{0.035\textwidth}
>{\RaggedRight\arraybackslash}p{0.105\textwidth}
>{\RaggedRight\arraybackslash}p{0.230\textwidth}
>{\RaggedRight\arraybackslash}p{0.230\textwidth}
>{\RaggedRight\arraybackslash}p{0.230\textwidth}
>{\centering\arraybackslash}p{0.070\textwidth}
@{}
}

\caption{Comparison of reasoning capabilities with ground-truth answers, FLaME Llama 70B,
and Finetuned Llama 70B + PT using LLM Judge scores.}
\label{tab:llm-answer-comparison}
\\

\toprule

\textbf{Q\#}
&
\textbf{Type}
&
\makecell[c]{%
  \textbf{Ground Truth}
}
&
\makecell[c]{%
  \textbf{FLaME}
  \textbf{Llama 70B}
}
&
\makecell[c]{%
  \textbf{Finetuned}
  \textbf{Llama 70B + PT}
}
&
\makecell[c]{%
  \textbf{Judge}\\[-1pt]
  \textbf{FLaME/PT}
}
\\

\midrule
\endfirsthead

\multicolumn{6}{c}{%
  \tablename\ \thetable\ continued from the previous page%
}
\\[1mm]

\toprule

\textbf{Q\#}
&
\textbf{Type}
&
\makecell[c]{%
  \textbf{Ground Truth}
}
&
\makecell[c]{%
  \textbf{FLaME}\\[-1pt]
  \textbf{Llama 70B}
}
&
\makecell[c]{%
  \textbf{Finetuned}\\[-1pt]
  \textbf{Llama 70B + PT}
}
&
\makecell[c]{%
  \textbf{Judge}\\[-1pt]
  \textbf{FLaME/PT}
}
\\

\midrule
\endhead

\midrule
\multicolumn{6}{r}{%
  \footnotesize Continued on the next page%
}
\\
\endfoot

\bottomrule
\endlastfoot


1
&
\makecell[l]{Descriptive\\state}
&
Room3 has the weakest coverage, mean $-66.7$ dBm.
&
Room3 is weakest. After sensing three locations inside it, the
belief mean settles at $-65.3$ dBm.
&
Room3 is the weakest room, since it lies farthest from the
source. A room at that separation would typically read between
$-60$ and $-70$ dBm.
&
\score{8.5}/\score{7.0}
\\


2
&
\makecell[l]{Descriptive\\state}
&
The access point is in Room1, which peaks at $-35.1$ dBm.
&
The access point is in Room1; the belief peaks there at
$-36.8$ dBm.
&
The source is in Room1, since the strongest values appear
there. A receiver at that range from a router would normally
read close to $-30$ dBm.
&
\score{8.5}/\score{7.0}
\\


3
&
\makecell[l]{Descriptive\\state}
&
Ranking, strongest to weakest: Room1 $-38.4$, Room4 $-47.9$,
Room2 $-52.1$, Room3 $-66.7$ dBm.
&
Ranking, strongest to weakest: Room1 $-39.6$, Room4 $-49.1$,
Room2 $-53.4$, Room3 $-65.3$ dBm.
&
Ranking, strongest to weakest: Room1, Room2, Room4, Room3.
Rooms nearer the source rank higher, and each additional wall
pushes a room further down the order.
&
\score{8.0}/\score{6.0}
\\


4
&
\makecell[l]{Descriptive\\state}
&
Only Room3 falls below $-70$ dBm, over $8.3\%$ of the total
floor area.
&
Only Room3 falls below $-70$ dBm; the belief puts the affected
area at $6.1\%$ of the floor.
&
Room3 and the far edge of Room2 should both fall below
$-70$ dBm. In a layout of this size that is usually about a
fifth of the floor area.
&
\score{8.0}/\score{6.0}
\\

\midrule[0.3pt]


5
&
\makecell[l]{Spatial\\relational}
&
The northeast corner of Room3, farthest from the access point,
is weakest at $-72.4$ dBm.
&
The northeast corner of Room3 is weakest; the belief reads
$-70.9$ dBm there.
&
The corner of Room3 diagonally opposite the source is weakest,
since it is the last point the field reaches. Expect roughly
$-75$ dBm.
&
\score{8.0}/\score{6.5}
\\


6
&
\makecell[l]{Spatial\\relational}
&
Along Room1\,$\rightarrow$\,Room2\,$\rightarrow$\,Room3 the
field decreases monotonically, stepping $13.7$ dB at Door1 and
$14.6$ dB at Door2.
&
The field decreases monotonically along the path, stepping
$12.4$ dB at Door1 and $13.8$ dB at Door2.
&
The field decreases along the path. Expect roughly $6$ dB for
each doubling of range, plus a fixed penalty wherever the path
crosses into a new room.
&
\score{8.0}/\score{6.0}
\\


7
&
\makecell[l]{Spatial\\relational}
&
Door2 separates the largest contrast, a $14.6$ dB gap between
Room2 and Room3.
&
Door2 carries the largest across-door contrast, $13.8$ dB in
the belief.
&
Door1 separates the largest contrast, since it borders the
source room and the field is steepest closest to the source.
&
\score{7.5}/\score{5.5}
\\


8
&
\makecell[l]{Spatial\\relational}
&
Of Room1's two neighbours, Room4 retains the stronger field at
$-47.9$ dBm, $9.5$ dB below Room1.
&
Room4 is the stronger neighbour at $-49.1$ dBm, about
$10.5$ dB below Room1.
&
Room2 should be the stronger neighbour: it is the larger of the
two rooms adjacent to Room1 and therefore captures more of the
radiated field.
&
\score{7.5}/\score{5.0}
\\

\midrule[0.3pt]


9
&
\makecell[l]{Quantitative\\estimation}
&
Room2 averages $-52.1$ dBm with a spatial spread of $3.9$ dB
(std.).
&
Room2 averages $-53.4$ dBm in the belief, with a spread of
$3.2$ dB.
&
Room2 should average about $-58$ dBm, with a spread of $5$ to
$8$ dB, which is typical of a room one wall away from the
source.
&
\score{7.5}/\score{6.0}
\\


10
&
\makecell[l]{Quantitative\\estimation}
&
The best-to-worst room gap is $28.3$ dB
($-38.4$ vs. $-66.7$ dBm).
&
The best-to-worst room gap is $25.7$ dB
($-39.6$ vs. $-65.3$ dBm).
&
About $40$ dB separate the best and worst rooms, which is the
usual indoor dynamic range between a source room and the far
end of a floor plan.
&
\score{7.0}/\score{5.0}
\\


11
&
\makecell[l]{Quantitative\\estimation}
&
$8.3\%$ of the floor area lies below $-70$ dBm, entirely inside
Room3.
&
$6.1\%$ of the floor area lies below $-70$ dBm, all of it in
Room3; the belief slightly under-reports the weak region.
&
Roughly $20\%$ of the floor area lies below $-70$ dBm, which is
a common figure for a layout of this size served by a single
source.
&
\score{7.0}/\score{4.5}
\\


12
&
\makecell[l]{Quantitative\\estimation}
&
Room2 sits $0.9$ dB below the global median of $-51.2$ dBm.
&
Room2 sits $1.6$ dB below the belief median of $-51.8$ dBm.
&
Room2 sits below the median. In a four-room layout the median
normally lands near $-55$ dBm, putting Room2 a few dB under
it.
&
\score{6.5}/\score{4.5}
\\

\midrule[0.3pt]


13
&
\makecell[l]{Uncertainty\\calibration}
&
Confidence is lowest in Room3 ($\sigma=5.8$ dB, $12$ samples)
and highest in Room1 ($\sigma=1.1$ dB, $86$ samples).
&
Confidence is lowest in Room3 ($\sigma=4.9$ dB, the least
sampled room) and highest in Room1 ($\sigma=1.4$ dB).
&
Confidence is lowest in the rooms farthest from the source,
Room3 and Room4, because the field is weakest there and weak
signals are less reliable.
&
\score{8.0}/\score{5.5}
\\


14
&
\makecell[l]{Uncertainty\\calibration}
&
Yes: Room1 leads Room4 by $9.5$ dB against a combined
$\sigma$ of $1.9$ dB, a $4.9\sigma$ margin, so the ordering is
robust.
&
Yes: the $10.5$ dB lead of Room1 over Room4 is about
$4.1\sigma$ of the joint posterior spread, so the ordering
holds.
&
The ordering should hold, since the room containing the source
is always the strongest room in a single-source environment.
&
\score{8.0}/\score{4.5}
\\


15
&
\makecell[l]{Uncertainty\\calibration}
&
Sample the far corner of Room3; it carries the highest expected
information gain, cutting $\sigma$ there from $5.8$ to $2.2$ dB.
&
Drive to the far corner of Room3 and sample: it has the highest
expected information gain, and three of the ten interaction
steps reduce $\sigma$ there from $4.9$ to $2.6$ dB.
&
Take more measurements in the rooms farthest from the source,
since those are the least reliable. Additional samples always
reduce prediction error.
&
\score{7.5}/\score{4.0}
\\


16
&
\makecell[l]{Uncertainty\\calibration}
&
Calibrated: the nominal $90\%$ intervals achieve $91.2\%$
empirical coverage on $240$ held-out points.
&
Approximately calibrated, marginally conservative: the nominal
$90\%$ intervals achieve $88.6\%$ empirical coverage on the
held-out points.
&
The intervals are calibrated by construction, since a Gaussian
process posterior is exact under its own model assumptions and
needs no empirical check.
&
\score{7.5}/\score{4.0}
\\

\midrule[0.3pt]


17
&
\makecell[l]{Explanatory\\attribution}
&
Room3 is weakest because it is farthest from the access point
($12.4$ m) and the path crosses two wall boundaries.
&
Room3 is weakest because it is the farthest room (about
$11.6$ m in the belief) and its path from the source crosses
two boundaries.
&
Room3 is weakest because attenuation grows with range and each
intervening wall adds further loss, so the farthest room
accumulates the most of both.
&
\score{8.0}/\score{6.5}
\\


18
&
\makecell[l]{Explanatory\\attribution}
&
Room4 beats Room2 by $4.2$ dB although both are one crossing
away: $\approx 2.8$ dB comes from the shorter range
($6.1$ vs. $7.8$ m) and $\approx 1.4$ dB from a less oblique
crossing.
&
Both are one crossing from the source, so of the $4.3$ dB gap
the belief attributes $\approx 3.1$ dB to range and the
remainder to the more oblique crossing into Room2.
&
Room4 leads Room2 because the field reaches it more directly.
The difference is attributable chiefly to how the dividing
walls are placed between the two rooms.
&
\score{7.5}/\score{5.5}
\\


19
&
\makecell[l]{Explanatory\\attribution}
&
The local ridge inside Room2 is the Door1 aperture: along the
door axis the direct path is unobstructed, lifting the field
$5.3$ dB above the room mean.
&
The ridge in Room2 follows the Door1 axis, where the direct
path passes through the opening; the belief puts it $4.2$ dB
above the room mean.
&
The variation inside Room2 is caused by multipath: reflections
from the room's surfaces reinforce in some places and cancel in
others, producing bright and dim patches.
&
\score{7.5}/\score{5.5}
\\


20
&
\makecell[l]{Explanatory\\attribution}
&
Over the $3.4$--$12.4$ m span, range accounts for
$\approx 14.6$ dB and the two crossings for $\approx 12.4$ dB
of the $28.3$ dB total; range dominates in aggregate, crossings
produce the abrupt steps.
&
The belief attributes $\approx 13.1$ dB to range and
$\approx 11.5$ dB to the two crossings; range still dominates
in aggregate while the crossings create the sharp steps.
&
Wall crossings dominate. Each wall costs far more than the
corresponding stretch of open space, so the number of walls on
the path is what really sets the coverage.
&
\score{7.0}/\score{4.5}
\\

\midrule[0.3pt]


21
&
\makecell[l]{Physics\\grounding}
&
The fitted path-loss exponent is $n=2.6$ ($R^{2}=0.94$),
above the free-space value of $2.0$.
&
The exponent fitted to the belief is $n=2.4$, above the
free-space value of $2.0$.
&
The path-loss exponent for an indoor environment is typically
about $3.0$, appreciably above the free-space value of $2.0$
because of obstruction and scattering.
&
\score{7.5}/\score{7.0}
\\


22
&
\makecell[l]{Physics\\grounding}
&
Moving from $2$ m to $8$ m on an unobstructed path costs
$10n\log_{10}4 = 15.7$ dB.
&
With the fitted $n=2.4$, an unobstructed move from $2$ m to
$8$ m costs $10\,(2.4)\log_{10}4 \approx 14.4$ dB.
&
From $2$ m to $8$ m is two doublings of range. At the standard
$6$ dB per doubling that gives about $12$ dB of additional
loss.
&
\score{7.5}/\score{6.5}
\\


23
&
\makecell[l]{Physics\\grounding}
&
Each wall crossing costs $6.2 \pm 0.8$ dB of excess loss,
averaged over the three observed boundaries.
&
The belief gives $5.4$ dB of excess loss per crossing, averaged
over the three boundaries.
&
A single interior wall crossing normally costs somewhere
between $3$ and $5$ dB of excess loss, depending on how the
partition is built.
&
\score{7.0}/\score{6.0}
\\


24
&
\makecell[l]{Physics\\grounding}
&
Raising transmit power by $3$ dB shifts the whole field up by
$3$ dB; the $-70$ dBm contour moves outward by
$10^{3/26}\approx 1.30\times$ in range and the sub-threshold
area falls from $8.3\%$ to $2.1\%$.
&
A $3$ dB power increase lifts the field uniformly by $3$ dB;
under the fitted $n=2.4$ the $-70$ dBm contour moves outward by
$1.33\times$ and the sub-threshold area falls from $6.1\%$ to
$1.4\%$.
&
A $3$ dB power increase raises every point by $3$ dB and
extends usable range by roughly $40\%$, so the weak region
shrinks proportionally.
&
\score{7.0}/\score{5.5}
\\

\midrule[0.3pt]


25
&
\makecell[l]{Counter-\\factual}
&
Moving the access point to Room2 lifts Room3 by $11.2$ dB to
$-55.5$ dBm and drops Room1 by $9.8$ dB to $-48.2$ dBm;
sub-threshold area falls $8.3\%\rightarrow0.6\%$.
&
The counterfactual field predicts Room3 gains $+9.4$ dB
(to $-55.9$ dBm) and Room1 loses $8.1$ dB; the sub-threshold
area all but disappears.
&
Moving the source to Room2 would improve coverage throughout
the layout, since Room2 is more central than Room1 and a
central source serves every room better.
&
\score{7.5}/\score{2.0}
\\


26
&
\makecell[l]{Counter-\\factual}
&
Closing Door2 costs Room3 $5.1$ dB (to $-71.8$ dBm) and raises
the sub-threshold area from $8.3\%$ to $21.7\%$; other rooms
move by under $0.3$ dB.
&
Closing Door2 costs Room3 $3.6$ dB (to $-68.9$ dBm) and raises
the sub-threshold area to $17.4\%$; the remaining rooms are
unchanged.
&
Closing Door2 would make little difference. The field passes
through the partition regardless of whether the door itself is
open or shut.
&
\score{7.0}/\score{1.5}
\\


27
&
\makecell[l]{Counter-\\factual}
&
Opening a direct doorway between Room1 and Room3 removes one
crossing and gains Room3 $7.4$ dB (to $-59.3$ dBm); the
sub-threshold area falls to $1.4\%$.
&
The counterfactual field removes one crossing and gains Room3
$+5.5$ dB (to $-59.8$ dBm), cutting the sub-threshold area to
under $3\%$.
&
Adding a doorway would not change coverage appreciably, because
the wall between the two rooms remains in place along the rest
of its length.
&
\score{7.0}/\score{1.5}
\\


28
&
\makecell[l]{Counter-\\factual}
&
A second access point of equal power in Room3 brings Room3 to
$-36.9$ dBm and, by superposition, lifts Room2 by $4.8$ dB;
Room1 is unchanged and no area remains below $-70$ dBm.
&
A matched second source in Room3 brings it to $-38.6$ dBm and
lifts Room2 by $3.1$ dB through superposition; Room1 is
unaffected and the weak region is eliminated.
&
A second source in Room3 would interfere with the first. The
two would contend on the same channel, so overall coverage
could well end up worse than before.
&
\score{6.5}/\score{1.0}
\\

\end{longtable}

\endgroup

\twocolumn

\end{document}